\documentclass[sigconf,nonacm]{acmart}
\setcopyright{none}
\ifcsname KV@Hyp@keeppdfinfo\endcsname
  \hypersetup{keeppdfinfo}
\fi

\usepackage{amsmath}
\usepackage{amsthm}
\usepackage{booktabs}
\usepackage{multirow}
\usepackage{graphicx}
\usepackage{xcolor}
\usepackage{colortbl}
\usepackage{pifont}
\usepackage{algorithm}
\usepackage{algpseudocode}
\usepackage{enumitem}
\usepackage{microtype}

\definecolor{ourrow}{RGB}{235,243,252}
\newcommand{\cmark}{\ding{51}}
\newcommand{\xmark}{\ding{55}}

\setlist{nosep,leftmargin=1.2em}

\newtheorem{proposition}{Proposition}

\newcommand{\DeConFlow}{\textsc{DeConFlow}}
\newcommand{\R}{\mathbb{R}}
\newcommand{\E}{\mathbb{E}}
\newcommand{\Cov}{\operatorname{Cov}}
\newcommand{\diag}{\operatorname{diag}}
\newcommand{\ind}{\mathbb{I}}
\newcommand{\code}[1]{\textnormal{\texttt{#1}}}

\title{Decoupled Conservation Flow Matching for Ambiguous Inverse Problems on Physical Networks}

\author{Yunxiao Liang}
\affiliation{%
  \department{School of Software Engineering}
  \institution{Xi'an Jiaotong University}
  \city{Xi'an}
  \country{China}
}

\begin{document}

\begin{abstract}
Inferring component faults and unobserved flows in physical networks from sparse pressure sensors is severely ill-posed: distinct anomalies yield indistinguishable pressures yet sharply different flows. Existing physics-constrained flow matching enforces conservation under \emph{known} operating conditions, leaving open a central question: \emph{when sparse faults and unknown diagnostic sinks (leaks) must be inferred jointly with conserved flows under $Au + B\ell = 0$, how can flow matching enforce exact conservation without distorting the posterior?}

We introduce \textbf{Decoupled Conservation Flow} (\DeConFlow), a permutation-equivariant flow-matching model evolving in scale-weighted, leak-decoupled coordinates $u = Pw + L\ell$. Deriving the exact block decomposition of coupled projection onto $\ker([A,B])$, we prove it anisotropically compresses sink prior covariance to $K_\ell = (I_k + L^\top L)^{-1} \preceq I_k$ and injects pipe errors via $K_\ell L^\top$; evolving directly in $(w,\ell)$ removes both distortions. We further show that coordinate-wise active/inactive weighting breaks fixed-$k$ realizability under ambiguity and triggers cross-block cancellation masking miscalibration. Across 21 real networks (an aircraft fuel manifold and 20 public hydraulic grids), our theory predicts empirical coupled compression ($\rho = 0.81\text{--}0.95$). Under a shared encoder, \DeConFlow\ lowers zero-shot leak RMSE by $24.5\%$ over coupled flow matching, preserves multimodal pump posteriors and misspecification coverage, and runs $6\text{--}60\times$ faster than diffusion and online solvers.
\end{abstract}


\maketitle

\section{Introduction}
\label{sec:intro}

Monitoring fluid, thermal, and aerospace distribution networks---from municipal water grids to multi-tank aircraft fuel manifolds---requires inferring component health and unobserved branch flows from sparse instrumentation. Operational networks typically instrument only $5\%\text{--}10\%$ of junctions with pressure gauges, leaving internal flows, valve degradations, pipe blockages, pump losses, and mid-pipe leaks unmeasured. Given graph $G$, operating regime $m$, and noisy sparse pressures $y_{\text{obs}}$, operators need the joint posterior over \emph{which} components failed (discrete support $z$), \emph{how severely} they degraded (amplitudes $\theta$), and \emph{what} the full internal state $(\Delta p, \Delta q_p, q_\ell)$ is.

\begin{figure*}[t]
  \centering
  \includegraphics[width=0.72\textwidth]{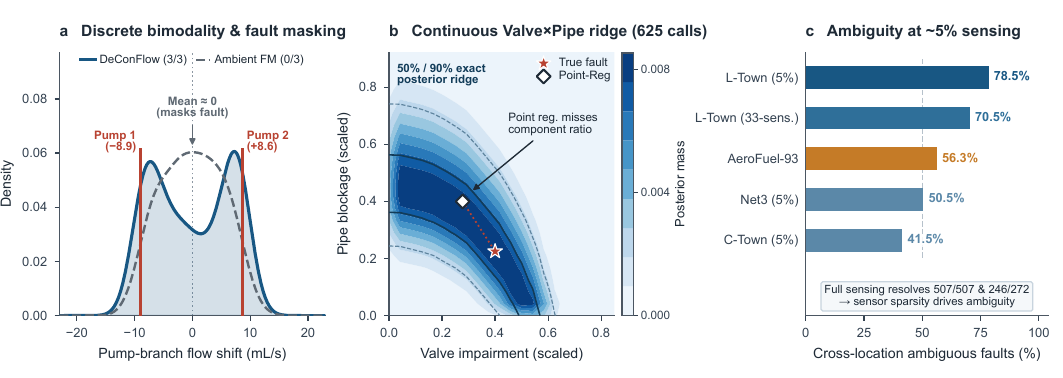}
  \caption{\textbf{Observational non-identifiability on physical networks under sparse pressure sensing.}
  \textbf{(a)}~Symmetric parallel fuel pumps in \code{AeroFuel-93} produce indistinguishable pressures under opposite flow shifts ($-8.9/+8.6$~mL/s): equal-prior averaging and unprojected \code{Ambient FM} collapse near zero, whereas intrinsic \DeConFlow\ recovers both modes across all seeds.
  \textbf{(b)}~Exact 625-call posterior ridge for series \code{Valve$\times$Pipe} degradation ($50\%/90\%$ HPD bands): point regression (\code{Point-Reg}) mis-assigns the component ratio.
  \textbf{(c)}~Cross-location ambiguity spans $41.5\%\text{--}78.5\%$ across four real networks at $\sim 5\%$ sensing and disappears under full sensing (Appendix Table~\ref{tab:e1_audit}).}
  \Description{Three-panel motivation figure showing bimodal dual-pump flow density comparing DeConFlow versus Ambient FM collapse, exact 625-call Valve times Pipe curved posterior ridge with Point-Reg error, and four-network non-identifiability prevalence bars.}
  \label{fig:overview}
\end{figure*}

A fundamental barrier is \textbf{observational non-identifiability}. Auditing four real engineering networks at $\sim 5\%$ pressure coverage, we find that $41.5\%\text{--}78.5\%$ of detectable faults admit a statistically indistinguishable competing anomaly at a distant component under realistic sensor noise, while series and parallel component pairs form continuous compensation ridges (Figure~\ref{fig:overview}). Deterministic regression and soft physics-informed networks average across incompatible explanations: for two symmetric parallel fuel pumps with opposite flow shifts, conditional expectation collapses near zero and masks an active fault.

Conditional Flow Matching (CFM)~\cite{lipman2023flow,wildberger2023fmpe} amortizes multimodal posteriors with fast ODE paths. Recent physics-constrained extensions enforce linear conservation via inference-time projection (\code{PCFM}~\cite{utkarsh2025pcfm}), graph curls (\code{PIFM-GN}~\cite{song2026pifmgn}), or weighted affine and null-space maps (\code{FSC}/\code{PACE}~\cite{wang2026fsc,wang2026pace}, \code{MRes-PIFM}~\cite{yang2026mrespifm}, \code{NSFM}~\cite{zhao2026nsfm}). Crucially, those formulations assume a \emph{known} constraint right-hand side determined by given operating conditions. Network fault inversion introduces a different geometric problem: \emph{when sparse faults and unknown diagnostic sinks $\ell$ are inferred jointly with conserved flows under $Au + B\ell = 0$, how can we enforce exact mass balance without corrupting posterior consistency?} We address this question with \textbf{Decoupled Conservation Flow} (\DeConFlow), which evolves natively in scale-weighted, leak-decoupled conservation coordinates (Figure~\ref{fig:architecture}).

\paragraph{Main Contributions}
\begin{itemize}
  \item \textbf{Coupled sink compression theory and leak-decoupled flow (Proposition~\ref{prop:decomp}).} We derive the exact block decomposition of coupled null-space projection onto $\ker([A,B])$, proving that it anisotropically compresses unknown diagnostic-sink prior covariance to $K_\ell = (I_k + L^\top L)^{-1}$ and injects pipe errors into sinks via $K_\ell L^\top$. \DeConFlow\ eliminates both distortions by evolving natively in scale-weighted decoupled coordinates $u = Pw + L\ell$, guaranteeing exact mass balance and zero-shot permutation equivariance.
  \item \textbf{Sparse flow-matching training and multi-block calibration pitfalls (Proposition~\ref{prop:bias}).} We show that extending coordinate-wise foreground/background weighting~\cite{wang2016sdne,wang2019adaptivewing,huang2026nostos} to sparse CFM with unknown support breaks fixed-$k$ marginal realizability whenever observational ambiguity exists ($\Delta_W > 0$), and identify pre-ranking cross-block error cancellation that masks miscalibration even under \code{TARP-CvM}~\cite{remy2026tarpcvm}. This motivates uniform-weight training and per-block calibration audits.
  \item \textbf{Multi-domain verification, causal attribution, and robustness.} Across 21 real networks and a 600-case blind lockbox under a shared encoder, $\kappa_r = (K_\ell)_{rr}$ predicts empirical coupled variance ratios ($\rho = 0.81\text{--}0.95$). Post-hoc decoupling already repairs \code{PCFM} calibration, while intrinsic \DeConFlow\ restores pipe-flow dispersion, reduces zero-shot leak RMSE by $24.5\%$ over coupled flow matching, preserves parallel-pump multimodality on both public \code{C-Town} and \code{AeroFuel-93}, maintains coverage under hydraulic misspecification, and runs $6\text{--}60\times$ faster than diffusion and online physics solvers.
\end{itemize}

\section{Problem Formulation and Non-Identifiability}
\label{sec:problem}

\subsection{Conservation-Constrained Network Inversion}

Let $G = (\mathcal{V}, \mathcal{E})$ be a directed physical flow network with $n = |\mathcal{V}|$ interior balance junctions (excluding fixed-head reservoirs or tanks), $q = |\mathcal{E}|$ physical links (pipes, valves, pumps, ejectors), and $k$ candidate mid-link leak sites ($k = 0$ for closed fuel manifolds). Let $C_p \in \{-1, 0, 1\}^{n \times q}$ and $C_\ell \in \{0, 1\}^{n \times k}$ denote the junction--link and junction--leak incidence matrices. Under operating regime $m$, the healthy state $(p^{(0)}_m, q^{(0)}_m)$ satisfies $C_p q^{(0)}_m = d_m$. A fault activates a sparse subset $S(z) \subseteq \{1, \dots, f\}$ of $f$ candidate mechanisms indexed by legal support $z \in \{1, \dots, H\}$ (single and dual faults), with continuous severities $\theta \in [0, 1]^f$ on $S(z)$. Given noisy sparse pressure observations $y_{\text{obs}} = \{\tilde{p}_i(\tau)\}_{i \in \mathcal{M},\, \tau \in \mathcal{T}}$ ($|\mathcal{M}|/n \approx 5\%\text{--}10\%$, $T=6$), we aim to sample from $p(z, \theta, \Delta p, \Delta q_p, q_\ell \mid y_{\text{obs}}, G, m)$ subject to incremental Kirchhoff mass balance:
\begin{equation}
  C_p \Delta q_p + C_\ell q_\ell = 0.
  \label{eq:kirchhoff}
\end{equation}
Introducing positive diagonal healthy-flow scale matrices $D_p = \diag(s_p) \succ 0$ and $D_\ell = \diag(s_\ell) \succ 0$ (zero fault leakage) and normalized increments $u = D_p^{-1}\Delta q_p \in \R^q$, $\ell = D_\ell^{-1}q_\ell \in \R^k$, Eq.~\eqref{eq:kirchhoff} becomes
\begin{equation}
  A u + B \ell = 0, \qquad A = C_p D_p \in \R^{n \times q},\quad B = C_\ell D_\ell \in \R^{n \times k}.
  \label{eq:scaled_cons}
\end{equation}

\paragraph{Why enforce linear mass balance rather than nonlinear energy equations?}
Head--flow constitutive laws (Hazen--Williams friction, valve losses, pump curves) are nonlinear, non-smooth, and explicitly depend on the \emph{unknown} fault parameters $\theta$. They therefore cannot define a $\theta$-independent manifold or tractable mid-trajectory projection without invoking an iterative physics solver at every ODE step. By contrast, Eq.~\eqref{eq:scaled_cons} defines an exact, $\theta$-invariant linear subspace common to fuel, water, DC power, and flow-balance networks. \DeConFlow\ enforces Eq.~\eqref{eq:scaled_cons} identically, learns nonlinear $(\theta, \Delta p, q)$ coupling from training trajectories ($98.6\%$ EPANET pressure-fit replay, Section~\ref{sec:single_results}), and can optionally warm-start exact solvers when extra compute is available (Section~\ref{sec:solvers}). Yet even on this linear subspace, Section~\ref{sec:prop1} proves that standard coupled projections distort unknown-sink posteriors.

\paragraph{Physical modeling boundary}
\code{AeroFuel-93} uses a validated lumped-parameter 1D transient DAE solver ($1.56\%$ steady-state MAPE against \code{Flowmaster}); the 20 hydraulic networks use \code{EPANET 2.2} demand-driven analysis. Neither models acoustic water hammer or compressibility, and observations include calibrated Gaussian sensor noise ($\sigma_p = 50$~Pa fuel; $\sigma_h = 0.10$~m water).

\subsection{Empirical Prevalence of Non-Identifiability}
\label{sec:audit}

To quantify posterior ambiguity before designing models, we audited exact simulator responses across four real topologies (\code{AeroFuel-93}, \code{Net3}, \code{C-Town}, and \code{L-Town}) at $\sim 5\%$ pressure coverage (Appendix Table~\ref{tab:e1_audit}). Among detectable anomalies ($\ge 95\%$ ideal Bayes detectability against healthy operation), we counted cases admitting a competing fault at a \emph{different} component with pairwise ideal discrimination $\le 75\%$:
\begin{itemize}
  \item \textbf{Pervasive cross-location ambiguity.} Between \textbf{41.5\%} (\code{C-Town}) and \textbf{78.5\%} (\code{L-Town}; \textbf{70.5\%} under its standard 33-sensor layout) of detectable faults exhibit cross-location confusion, with \textbf{50.5\%} in \code{Net3} and \textbf{56.3\%} in \code{AeroFuel-93}. Full nodal sensing resolves $507/507$ ambiguous \code{AeroFuel-93} cases and $246/272$ \code{L-Town} cases, confirming that sensor sparsity drives ambiguity.
  \item \textbf{Broken symmetry and continuous ridges.} Breaking \code{AeroFuel-93} dual-pump symmetry with a $15\%$ side tap still leaves pairwise discrimination at $51.9\%\text{--}65.9\%$ despite substantial internal flow shifts. Moreover, $72.5\%$ of series \code{Valve$\times$Pipe} pairs and $65.0\%$ of parallel \code{Dual-Pump} pairs form continuous compensation bands (Figure~\ref{fig:overview}b), whereas negative controls show zero timing$\times$magnitude banding.
\end{itemize}

\section{Methodology: \DeConFlow}
\label{sec:method}

\begin{figure*}[t]
  \centering
  \includegraphics[width=0.68\textwidth]{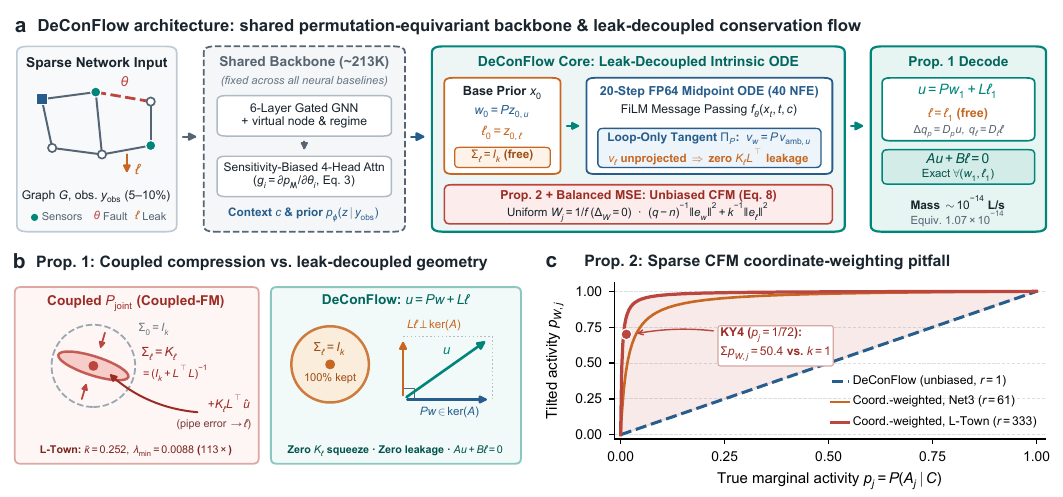}
  \caption{\textbf{\DeConFlow\ architecture, leak-decoupled conservation geometry, and sparse flow-matching pitfall.}
  \textbf{(a)}~Pipeline separating the shared equivariant backbone (fixed across all neural baselines) from \DeConFlow's intrinsic core: uncompressed leak prior ($\Sigma_\ell=I_k$), 20-step FP64 midpoint ODE with loop-only tangent projection $\Pi_P$, unbiased balanced MSE (Eq.~\eqref{eq:loss}), and exact decode $u=Pw_1+L\ell_1 \Rightarrow Au+B\ell=0$.
  \textbf{(b)}~Proposition~\ref{prop:decomp}: coupled projection $P_{\text{joint}}$ compresses $\Sigma_\ell \to K_\ell$ (up to $113\times$ on \code{L-Town}) and injects pipe error via $K_\ell L^\top$, whereas $u=Pw+L\ell$ preserves $\Sigma_\ell=I_k$ with $Pw \perp L\ell$.
  \textbf{(c)}~Proposition~\ref{prop:bias}: coordinate-wise foreground/background weighting bends marginal activation $p_j$ upward under ambiguity, whereas uniform weighting ($r=1$) remains unbiased ($\Delta_W=0$).}
  \Description{Three-panel architecture and innovation schematic showing the DeConFlow pipeline separating shared backbone from decoupled intrinsic ODE, Proposition 1 coupled covariance compression versus orthogonal leak-decoupled geometry, and Proposition 2 sparse coordinate-weighting marginal-tilting curves.}
  \label{fig:architecture}
\end{figure*}

\DeConFlow\ combines a shared permutation-equivariant graph backbone---held fixed across all neural baselines---with leak-decoupled conservation geometry (Proposition~\ref{prop:decomp}) and unbiased sparse flow-matching supervision (Proposition~\ref{prop:bias}), as summarized in Figure~\ref{fig:architecture}.

\subsection{Shared Permutation-Equivariant Graph Backbone}
\label{sec:backbone}

All neural models share the \textbf{identical} $\approx 213\text{K}$-parameter encoder so that comparisons isolate conservation geometry and training loss rather than network capacity. Each junction $v \in \mathcal{V}$ receives its sensor mask $\ind[v \in \mathcal{M}]$, masked pressures $\tilde{p}_v(\mathcal{T})\ind[v \in \mathcal{M}]$, healthy pressure, sensor distance, and link attributes, processed by a 6-layer gated GNN with a virtual node (4 layers on \code{AeroFuel-93}) and regime embedding to produce embeddings $(h_v, e_j) \in \R^{64}$. Using nominal healthy sensitivities $g_i = \partial p_{\mathcal{M}} / \partial \theta_i$, each candidate fault $i \in \{1, \dots, f\}$ receives alignment features and 4-head self-attention biased by sensitivity cosine and log-norm ratio:
\begin{equation}
  \begin{aligned}
    \operatorname{Attn}_{ij} &= \frac{Q_i K_j^\top}{\sqrt{d_h}} + \lambda_1^{(h)} \frac{g_i^\top g_j}{\|g_i\|_2 \|g_j\|_2} \\
    &\quad + \lambda_2^{(h)} \operatorname{clip}_{[-15,15]}\!\left(\log \frac{\|g_i\|_2 + \epsilon}{\|g_j\|_2 + \epsilon}\right).
  \end{aligned}
  \label{eq:attn}
\end{equation}
A readout combined with legal support incidence $L_{\text{sup}} \in \{0, 1\}^{H \times f}$ yields temperature-calibrated support probabilities $p_\phi(z \mid y_{\text{obs}}, G)$. Every operation is strictly permutation-equivariant across arbitrary node and link relabelings.

\subsection{Proposition 1: Coupled Sink Compression and Leak-Decoupled Flow}
\label{sec:prop1}

Recent null-space flow-matching methods~\cite{wang2026fsc,wang2026pace,yang2026mrespifm,zhao2026nsfm} enforce affine constraints $C_h(c)u = d_h(c)$ or $M x = y$ via weighted projections and pseudoinverse-plus-null-space maps when the right-hand side is a \emph{known} condition. In our conservation law $Au + B\ell = 0$ (Eq.~\eqref{eq:scaled_cons}), however, the diagnostic sinks $\ell \in \R^k$ are \emph{unknown inference targets generated jointly with pipe flows $u$}. Assuming full row rank $n$ of $A = C_p D_p$ (guaranteed whenever each connected component has at least one fixed-head boundary), we define
\begin{equation}
  H = (A A^\top)^{-1},\quad P = I_q - A^\top H A,\quad L = -A^\top H B,
  \label{eq:ops}
\end{equation}
and $K_\ell := (I_k + L^\top L)^{-1} \preceq I_k$. This yields our \emph{leak-decoupled} encode and decode maps over pipe-loop coordinates $w \in \ker(A)$ and unconstrained diagnostic sinks $\ell \in \R^k$:
\begin{equation}
  \text{Encode:}\; w = P(u - L\ell),\; \ell = \ell; \qquad \text{Decode:}\; u = P w + L \ell,\; \ell = \ell.
  \label{eq:encdec}
\end{equation}
In contrast, applying a standard weighted coupled null-space projector $P_{\text{joint}} = I_{q+k} - M^\top (MM^\top)^{-1} M$ onto $\ker(M)$ for $M = [A, B]$ (as in weighted coupled post-hoc projection or \code{Coupled-FM (FSC)}) structurally distorts $\ell$:

\begin{proposition}[Block Decomposition, Anisotropic Compression, and Equivariance]
\label{prop:decomp}
Under full row rank of $A$:
\begin{enumerate}
  \item \textbf{Exact conservation and equivariance of Eq.~\eqref{eq:encdec}.} For every $(w,\ell)\in\R^q\times\R^k$, $u = Pw + L\ell$ satisfies $Au + B\ell = 0$ identically, every feasible $(u,\ell)$ is recovered via $w = u - L\ell \in \ker(A)$, and under arbitrary relabelings $R\in\Pi_n, S\in\Pi_q, T\in\Pi_k$ ($A'=RAS^\top, B'=RBT^\top$), $P'=SPS^\top$ and $L'=SLT^\top$, preserving permutation equivariance.
  \item \textbf{Coupled null-space block decomposition.} Using $L^\top L = B^\top H B$ and $K_\ell = (I_k + L^\top L)^{-1} \preceq I_k$, the joint orthogonal projector onto $\ker([A,B])$ satisfies
  \begin{equation}
    P_{\text{joint}} =
    \begin{bmatrix}
      P + L K_\ell L^\top & L K_\ell \\
      K_\ell L^\top & K_\ell
    \end{bmatrix}.
    \label{eq:pjoint_block}
  \end{equation}
  Consequently, under isotropic Gaussian base noise $\epsilon \sim \mathcal{N}(0, I_{q+k})$, coupled projection compresses the leak prior covariance to $\Sigma_\ell^{\text{coupled}} = K_\ell \preceq I_k = \Sigma_\ell^{\text{ours}}$ (with per-leak variance retention $\kappa_r = (K_\ell)_{rr} \in (0,1]$) and rewrites any unconstrained update $(\hat{u},\hat{\ell})$ as $\ell^{\text{coupled}} = K_\ell \hat{\ell} + K_\ell L^\top \hat{u}$, injecting pipe-flow error into leaks with gain $\gamma_r = \|(K_\ell L^\top)_{r,:}\|_2 = \sqrt{(K_\ell - K_\ell^2)_{rr}}$.
\end{enumerate}
\end{proposition}

\begin{proof}
(1)~From Eq.~\eqref{eq:ops}, $AP=0$ and $AL=-B$, so $A(Pw+L\ell)+B\ell=0$; feasibility $Au+B\ell=0$ implies $u-L\ell\in\ker(A)$ and $P(u-L\ell)+L\ell=u$. Orthogonality of $R,S$ gives $H'=RHR^\top$, $P'=SPS^\top$, and $L'=SLT^\top$.
(2)~Because $L^\top L = B^\top H A A^\top H B = B^\top H B$, Woodbury yields $(AA^\top + BB^\top)^{-1} = H - H B K_\ell B^\top H$. Substituting into $I_{q+k} - [A,B]^\top(AA^\top+BB^\top)^{-1}[A,B]$ and simplifying via $I_k - L^\top L + L^\top L K_\ell L^\top L = K_\ell$ and $L^\top(I_k - L^\top L K_\ell) = K_\ell L^\top$ gives Eq.~\eqref{eq:pjoint_block}. Since $P_{\text{joint}}$ is symmetric idempotent, $\Cov(P_{\text{joint}}\epsilon) = P_{\text{joint}}$, whose leak block is $K_\ell \preceq I_k$; moreover $(K_\ell L^\top)(L K_\ell) = K_\ell (L^\top L) K_\ell = K_\ell(I_k - K_\ell)$.
\end{proof}

Physically, $L^\top L = B^\top (AA^\top)^{-1} B$ measures the normalized hydraulic energy required to route unit leaks to fixed-head boundaries. Peripheral or densely coupled leaks exhibit large $L^\top L$ eigenvalues, so $P_{\text{joint}}$ strongly shrinks $\kappa_r$ (down to $\bar{\kappa}=0.252$ and $\lambda_{\min}=0.0088$ on 48-leak \code{L-Town}, a $113\times$ variance loss) while mixing discrepancies from $q \gg k$ pipes into $\ell$. Healthy-flow weighting $A = C_p D_p$ prevents minor-branch variance blowup, while decoupling $\ell$ preserves $\Sigma_\ell = I_k$ identically. For closed networks with no leaks ($k=0$, \code{AeroFuel-93}), Eq.~\eqref{eq:encdec} reduces to loop-space projection $u = Pw$.

\subsection{Proposition 2: Sparse Training and Calibration Pitfalls}
\label{sec:prop2}

Let $Y = (y_{\text{obs}}, \mathcal{M}, m, G)$, $X_1 \in \R^D$ be the target joint state (scaled severities $4\theta$, pressures $\Delta p$, and flow coordinates), $X_0 \sim \mathcal{N}(0, I)$ independent of $(X_1, Y)$, $X_t = (1-t) X_0 + t X_1$ for $t \sim \mathcal{U}(0, 1)$, $U = X_1 - X_0$, and $C = (X_t, t, Y)$. Prior works on reward- and decision-weighted flow matching~\cite{fan2025rewardfm,xie2026dwfm} showed that weighting each sample by a \emph{scalar} factor $w(X_1)$ tilts the learned velocity toward a valid reweighted joint distribution $q_w(X_1 \mid Y) \propto w(X_1) p(X_1 \mid Y)$ that preserves fixed-$k$ sparsity. Meanwhile, sparse graph reconstruction often penalizes errors on nonzero entries more heavily~\cite{wang2016sdne}, heatmap regression emphasizes foreground and nearby background pixels~\cite{wang2019adaptivewing}, and recent video flow matching averages velocity errors within annotation-defined regions before weighting the regional means~\cite{huang2026nostos}. Following that same intuition to avoid all-zero collapse when only $k \in \{1,2\}$ of $f \in [15,144]$ fault coordinates are active, our coordinate-weighted (\code{CW}) baseline assigns a fraction $a$ (e.g., $a=0.7$) of the fault loss uniformly across the $k$ active coordinates and $1-a$ across the $f-k$ inactive ones. When the active support itself is unknown, however, we prove that such target-dependent coordinate weighting breaks fixed-$k$ marginal realizability whenever observational ambiguity exists.

\begin{proposition}[Coordinate-Wise Support Incompatibility]
\label{prop:bias}
Suppose coordinate $j \in \{1,\dots,f\}$ carries a non-negative random weight $W_j$ with $0 < \E[W_j \mid C] < \infty$ in $\mathcal{L}_W(v) = \E[\sum_j W_j (v_j(C) - U_j)^2]$. Following weighted CFM projection~\cite{fan2025rewardfm,xie2026dwfm}, the unique minimizer satisfies $v^*_{j,W}(C) = \E[U_j \mid C] + \Cov(W_j, U_j \mid C)/\E[W_j \mid C]$, which is unbiased iff $\Cov(W_j, U_j \mid C) = 0$ (in particular, whenever $W_j$ is $C$-measurable). Suppose the conditional support has fixed cardinality $|S(z)| = k$ ($\sum_{j=1}^f p_j = k$ where $p_j = P(A_j \mid C)$ for $A_j = \{X_{1,j} > 0\}$), and $W_j = \frac{a}{k}\ind[A_j] + \frac{1-a}{f-k}\ind[A_j^c]$ with $r = \frac{a(f-k)}{(1-a)k} > 1$. Then the coordinate-wise tilted activation weight $p_{W,j} = \frac{r p_j}{1+(r-1)p_j}$ satisfies
\begin{equation}
  \Delta_W(C) := \sum_{j=1}^{f} p_{W,j} - k = (r - 1)\sum_{j=1}^{f}\frac{p_j(1 - p_j)}{1 + (r - 1)p_j}.
  \label{eq:prop1_incompat}
\end{equation}
Consequently, $\Delta_W(C) > 0$ \emph{if and only if} $\exists j$ with $0 < p_j < 1$: under any non-identifiability, $\{p_{W,j}\}_{j=1}^f$ cannot be the marginals of any valid $k$-sparse joint distribution.
\end{proposition}

\begin{proof}
Conditioning on $C$, $\E[W_j \ind[A_j] \mid C] = (a/k)p_j$ and $\E[W_j \ind[A_j^c] \mid C] = \frac{1-a}{f-k}(1-p_j)$, giving $p_{W,j} = \frac{r p_j}{1+(r-1)p_j}$ and $p_{W,j} - p_j = \frac{(r-1)p_j(1-p_j)}{1+(r-1)p_j}$. Summing over $j=1,\dots,f$ with $\sum_j p_j = k$ yields Eq.~\eqref{eq:prop1_incompat}. Since $r > 1$ and $1+(r-1)p_j > 0$, each term is non-negative and vanishes iff $p_j \in \{0,1\}$.
\end{proof}

\paragraph{Practical guidance}
When faults are uniquely identifiable ($p_j \in \{0,1\}$), $\Delta_W = 0$. Under observational ambiguity ($0 < p_j \ll 1$), the odds factor $r = \frac{7}{3}(f-1)$ reaches $61\times$ on \code{Net3} and $333\times$ on \code{L-Town} for $k=1$: on maximally ambiguous \code{KY4} ($p_j = 1/72$), $\sum_j p_{W,j} = 50.4$ versus $k=1$, pulling trajectories off the sparse manifold and inducing cross-block calibration cancellation (Section~\ref{sec:cross_results}). Screening $C$-measurable weights on the validation graphs (uniform weighting vs.\ detached predicted weights) lowered validation TARP from $0.314$ to $0.088\text{--}0.109$; standard uniform weighting ($W_j = 1/f$, validation TARP $0.088$) was locked across all primary comparisons.

\subsection{Intrinsic Velocity Field, Training, and Sampling}
\label{sec:train}

Three FiLM-conditioned message-passing layers predict $v_\theta(x_t, t \mid Y)$ on a heterogeneous variable graph spanning all $D = f+n+q+k$ coordinates. Tangency to the conservation manifold is enforced solely on the pipe-loop block via $v_w = P v_{\text{amb},u}$, leaving $(v_\theta, v_{\Delta p}, v_\ell)$ unconstrained. Normalizing loop MSE by effective dimension $q-n$ and balancing pipe loops and leaks equally yields our unbiased objective:
\begin{equation}
  \begin{aligned}
  \mathcal{L}_{\text{\DeConFlow}} &= \frac{1}{3}\!\left(\frac{1}{f}\sum_{j=1}^f e_{\theta,j}^2 + \frac{1}{n}\sum_{v=1}^n e_{p,v}^2\right. \\
  &\quad\left.+ \frac{1}{2}\!\left[\frac{1}{q-n}\sum_{j=1}^q e_{w,j}^2 + \frac{1}{k}\sum_{r=1}^k e_{\ell,r}^2\right]\right) + 0.15\,\mathcal{L}_{\text{CE}}(z).
  \end{aligned}
  \label{eq:loss}
\end{equation}
When $k=0$, the flow term reduces to $\frac{1}{q-n}\sum_j e_{w,j}^2$. Because $Pw \perp L\ell$, supervising decoded pipe flow $u$ instead of loop coordinates $w$ introduces an implicit anisotropic leak penalty $\|e_u\|^2 = \|e_{Pw}\|^2 + e_\ell^\top (L^\top L) e_\ell$ (up to $42.4\times$ extra directional weight on \code{L-Town}); supervising $(w,\ell)$ orthogonally in Eq.~\eqref{eq:loss} removes this hidden coupling. Training uses random sensor masks ($5\%\text{--}10\%$ plus $0\text{--}3$ extra sensors). Algorithm~\ref{alg:deconflow} details training and 20-step FP64 midpoint sampling (40 NFE), followed by nearest legal support decoding and upper-only reflection on active $\theta_j > 1$. On ill-conditioned graphs where $\kappa(AA^\top) = \kappa(A)^2$ degrades Cholesky factorization, QR with residual refinement achieves $<10^{-13}$ precision across all 20 public hydraulic networks.

\begin{algorithm}[t]
\caption{\DeConFlow: Unbiased Training and Exact Sampling}
\label{alg:deconflow}
\scriptsize
\begin{algorithmic}[1]
  \State \textbf{Precompute once/$G$:} FP64 Cholesky/QR $P, L$ (Eq.~\eqref{eq:ops}) and nominal sensitivities $\{g_i\}$.
  \Statex \textbf{Training:} Encode $w_1\!\leftarrow\!P(u-L\ell)$, $x_1=(4\theta,\Delta p,w_1,\ell)$; sample $t\!\sim\!\mathcal{U}(0,1)$, $z_0\!\sim\!\mathcal{N}(0,I_D)$, $x_{0,w}\!\leftarrow\!P z_{0,u}$, $x_t=(1-t)x_0+tx_1$; predict $v=\Pi_P f_\theta(x_t,t,c)$ and update via unbiased Eq.~\eqref{eq:loss}.
  \Statex \textbf{Sampling ($K$ draws, 20 FP64 midpoint steps, 40 NFE):} Set $x_0=(z_{0,\theta},z_{0,p},Pz_{0,u},z_{0,\ell})$ ($\Sigma_\ell=I_k$).
  \For{$s = 0,\dots,19$ ($\Delta t = 1/20$, $t_s = s\Delta t$)}
    \State $v_1 \leftarrow \Pi_P f_\theta(x_{t_s}, t_s, c)$;\quad $x_{\text{mid}}\leftarrow x_{t_s} + \frac{\Delta t}{2} v_1$;\quad $x_{t_s+\Delta t}\leftarrow x_{t_s} + \Delta t\,\Pi_P f_\theta(x_{\text{mid}}, t_s+\frac{\Delta t}{2}, c)$
  \EndFor
  \State Decode $u \leftarrow Pw_1 + L\ell_1$, $\Delta q_p \leftarrow D_p u$, $q_\ell \leftarrow D_\ell \ell_1$; nearest legal support + upper-reflect active $\theta_j > 1$.
\end{algorithmic}
\end{algorithm}

\section{Experimental Setup}
\label{sec:setup}

\begin{table*}[t]
  \centering
  \caption{\textbf{Cross-topology zero-shot results on four unseen hydraulic networks} (\code{Net3}, \code{C-Town}, \code{Balerma}, \code{KY4}; 3 seeds, $K=64$; leak RMSE and nodal imbalance in L/s). \textbf{Bold} = best conservation-exact in Block~(i) (\code{Ambient FM}$^\dagger$ is unprojected: $7.00$~L/s RMS imbalance, max $3{,}144.6$~L/s on one zero-leak \code{Net3} node). \textbf{\code{Coupled-FM (FSC)} shares our encoder, unbiased loss, and scaling matrices.} Block~(ii) isolates post-hoc Prop.~\ref{prop:decomp} ablations ($^\ddagger$), the four-stage intrinsic causal ladder, and the Prop.~\ref{prop:bias} coordinate-weighted pitfall. Uniform A800 latencies ($\text{batch}=1, K=64$): \DeConFlow\ ($77.4$~ms) runs $36\text{--}60\times$ faster than \code{Online-GN} ($2{,}282\text{--}5{,}497$~ms, Table~\ref{tab:solvers}) with only $+2.1\%$/$+6.2\%$ overhead over \code{Coupled-FM}/\code{Ambient FM}.}
  \label{tab:cross}
  \scriptsize
  \setlength{\tabcolsep}{3.0pt}
  \renewcommand{\arraystretch}{0.82}
  \begin{tabular}{lccccccccc}
    \toprule
    Method & Nodal Imb.\ $\downarrow$ & J-TARP $\downarrow$ & L-TARP $\downarrow$ & S-TARP $\downarrow$ & Tot.\ Leak RMSE $\downarrow$ & Pipe/Leak sp/R & Joint ES $\downarrow$ & Top-1 $\uparrow$ & ms \\
    \midrule
    \multicolumn{10}{l}{\textit{(i) External \& Paradigmatic Baselines vs.\ \DeConFlow\ (Ours)}} \\
    \code{PI-GNN} (soft penalty) & 0.089 & 0.344 & 0.241 & 0.274 & --- & 0.00 / 0.00 & 0.180 & 0.377 & 4.8 \\
    \code{Graph-MDN} (parametric) & 48.79 & 0.382 & 0.346 & 0.375 & --- & 4.82 / 4.03 & 0.264 & 0.202 & 5.0 \\
    \code{Ambient FM} (\code{FMPE}, unproj.)$^\dagger$ & 7.00 & 0.124 & 0.057 & 0.150 & 1.431$^\dagger$ & 1.45 / 1.01 & 0.124 & 0.382 & 72.8 \\
    \code{PCFM} (unweighted coupled) & $7.3\times 10^{-15}$ & 0.318 & 0.321 & 0.327 & --- & 4.73 / 5.58 & 0.163 & 0.382 & 73.9 \\
    \code{Coupled-FM (FSC)} ($\ker([A,B])$) & $6.8\times 10^{-15}$ & 0.100 & 0.064 & \textbf{0.091} & 2.077 & 0.84 / 1.17 & 0.124 & \textbf{0.386} & 75.7 \\
    \rowcolor{ourrow}\textbf{\DeConFlow\ (Ours)} & $6.9\times 10^{-15}$ & \textbf{0.076} & \textbf{0.051} & \textbf{0.091} & \textbf{1.567} & \textbf{0.84 / 1.04} & \textbf{0.123} & 0.384 & 77.4 \\
    \midrule
    \multicolumn{10}{l}{\textit{(ii) Controlled \& Causal Ablations of \DeConFlow\ (Post-Hoc Prop.~\ref{prop:decomp}, Four-Stage Intrinsic Ladder, and Prop.~\ref{prop:bias} Pitfall)}} \\
    \code{PostHoc-UnwDec} (unw.\ decoupled) & $8.7\times 10^{-15}$ & 0.260 & 0.057 & 0.275 & --- & 3.66 / 1.01 & 0.152 & 0.382 & 74.2 \\
    \code{PostHoc-WCoupled} (weighted coupled)$^\ddagger$ & $7.5\times 10^{-15}$ & 0.066 & 0.071 & 0.079 & 1.589 & 0.42 / 0.84 & 0.124 & 0.382 & 73.5 \\
    \code{PostHoc-Dec} (Prop.~\ref{prop:decomp} terminal)$^\ddagger$ & $6.8\times 10^{-15}$ & 0.070 & 0.057 & 0.085 & 1.431 & 0.50 / 1.01 & 0.124 & 0.382 & 73.5 \\
    \code{PostHoc-Step} (Prop.~\ref{prop:decomp} 20-step)$^\ddagger$ & $6.8\times 10^{-15}$ & 0.074 & 0.061 & 0.100 & --- & 0.56 / 1.19 & 0.125 & 0.382 & 77.2 \\
    \cmidrule(lr){1-10}
    \code{+BalLoss} (coupled + balanced MSE) & $6.8\times 10^{-15}$ & 0.088 & 0.059 & 0.094 & 1.778 & 0.87 / 1.08 & 0.123 & 0.388 & 75.5 \\
    \code{+DecPrior} (+ decoupled prior $\Sigma_\ell\!=\!I_k$) & $6.8\times 10^{-15}$ & 0.078 & 0.056 & 0.075 & 1.707 & 0.78 / 1.07 & 0.124 & 0.382 & 75.9 \\
    \code{+DecVel} (+ decoupled vel., $u$-MSE) & $6.9\times 10^{-15}$ & 0.089 & 0.060 & 0.105 & 1.651 & 0.86 / 1.04 & 0.124 & 0.378 & 77.8 \\
    \code{DeConFlow (coord.-w.)} (Prop.~\ref{prop:bias} pitfall) & $7.2\times 10^{-15}$ & 0.438 & 0.272 & 0.252 & --- & 0.74 / 0.88 & 0.194 & 0.374 & 78.3 \\
    \bottomrule
  \end{tabular}
\end{table*}

\paragraph{Multi-domain benchmarks and blind lockbox (21 real networks, $>20{,}000$ trajectories)}
We evaluate across three complementary domains:
(1)~\textbf{Cross-topology zero-shot benchmark (19 public EPANET~2.2 graphs)} deduplicated by content fingerprints from KIOS, Kentucky WDST, WNTR, and DiTEC-WDN~\cite{truong2025ditecwdn}, split into \textbf{12 training}, \textbf{3 validation}, and \textbf{4 unseen test graphs} spanning a $10\times$ size range---\code{Net3} ($n=92, q=119, k=9$), \code{C-Town} ($n=388, q=444, k=19$), \code{Balerma} ($n=443, q=454, k=21$), and \code{KY4} ($n=959, q=1{,}158, k=24$)---with $7{,}680$ trajectories ($240$ per test graph across 4 regimes, $5\%\text{--}10\%$ sensors, $\sigma_h=0.10$~m).
(2)~\textbf{Large single-network \code{L-Town} (EPANET~2.2)}: $n=782, q=909, k=48$ leaks ($f=144$, single and dual faults), $6{,}000$ trajectories ($4{,}200/900/900$) plus \textbf{300 strictly blind lockbox cases}.
(3)~\textbf{Transient aircraft fuel manifold \code{AeroFuel-93} (anonymized 1D DAE solver)}: 93-node closed manifold ($f=15, k=0$), $5{,}500$ regular trajectories ($3{,}850/825/825$, including series \code{Valve$\times$Pipe} and parallel \code{Dual-Pump} fault pairs), $5{,}000$ exact $25\times 25$ posterior grid evaluations, symmetric dual-pump cases (\code{SymPump}), two unseen sensor layouts, and \textbf{300 strictly blind lockbox cases} ($\sigma_p=50$~Pa).

\paragraph{Controlled baselines and evaluation metrics}
All neural baselines use the \textbf{identical} $\approx 213\text{K}$-parameter encoder (Section~\ref{sec:backbone}), 3 random seeds (\code{42--44}), $K=64$ draws per case, and 4,000-resample case-paired $95\%$ confidence intervals:
\code{PI-GNN} (soft conservation penalty), \code{Point-Reg} (deterministic regression), \code{Graph-MDN} (parametric mixture density), \code{Ambient FM} (unprojected \code{FMPE}~\cite{wildberger2023fmpe}), \code{Graph-DDPM} (\code{DDIM-20/250}, following \code{DiffusionPDE}~\cite{huang2024diffusionpde} on the same backbone and coordinates), \code{PCFM}~\cite{utkarsh2025pcfm} (unweighted coupled terminal projection), our $2\times 2$ + multi-step post-hoc ablations (\code{PostHoc-UnwDec}, \code{PostHoc-WCoupled}, \code{PostHoc-Dec}, \code{PostHoc-Step}), and a strengthened \code{Coupled-FM (FSC)}~\cite{wang2026fsc} baseline that inherits \emph{our} shared encoder, unbiased loss, and scaling matrices $(D_p, D_\ell)$---together with our intermediate causal steps \code{+BalLoss}, \code{+DecPrior}, and \code{+DecVel}. We further compare against spectral reconstruction \code{PhiGIP}~\cite{man2026phigip} and exact physics solvers \code{Offline-Bayes} (importance-weighted simulation library) and \code{Online-GN} (multi-start Gauss--Newton, 32 cases per unseen network).

Metrics span joint Energy Score (\code{ES}), 2D sliced Wasserstein (\code{SW1}), joint and block-wise \code{TARP}/\code{TARP-CvM}~\cite{lemos2023tarp,remy2026tarpcvm}, spread-to-RMSE dispersion (\code{sp/R}, ideal $=1.0$), total and active-site leak RMSE, 90\% interval coverage, 5-way single-leak coverage (\code{Cov5}), nodal mass imbalance RMS, unclipped EPANET physical replay ($\le 1.5\sigma$ pressure fit within legal bounds), bimodal pass rate ($3/3$ seeds), fault masking rate (\code{FMR}), Top-1 localization, exact support recall, 90\% search containment/length, and uniform dedicated-A800 latency.

\section{Experimental Results and Analysis}
\label{sec:results}

\subsection{Theory Verification, Zero-Shot Transfer, and Causal Attribution}
\label{sec:cross_results}

Table~\ref{tab:cross} summarizes cross-topology zero-shot performance on the four unseen hydraulic networks ($960$ test cases $\times 3$ seeds). Under a shared encoder and unbiased training, pressure-dominated \code{Joint ES} and ambiguity-limited \code{Top-1} tighten across flow models, whereas conservation accuracy, posterior calibration, leak error, and dispersion separate the methods cleanly. Two regimes emerge. First, applying Proposition~\ref{prop:decomp} post-hoc (\code{PostHoc-Dec}) already eliminates \code{Ambient FM}'s $7.00$~L/s mass imbalance while retaining its $1.431$~L/s leak RMSE and cutting \code{PCFM}'s Joint TARP by $4.5\times$ ($0.318 \to 0.070$); however, terminal projection severely under-disperses pipe flows (\code{sp/R} $0.50$) and collapses bimodal pump posteriors (Section~\ref{sec:single_results}). Second, full intrinsic \DeConFlow\ restores calibrated pipe dispersion (\code{sp/R} $0.84$) and outperforms all intrinsic models---reducing zero-shot leak RMSE by \textbf{24.5\%} ($2.077 \to 1.567$~L/s) and Joint TARP by \textbf{24\%} over \code{Coupled-FM (FSC)} at only $+1.7$~ms overhead, while lowering Joint TARP $4.2\text{--}5.0\times$ relative to \code{PCFM}, \code{PI-GNN}, and \code{Graph-MDN}.

\begin{figure}[t]
  \centering
  \includegraphics[width=0.80\columnwidth]{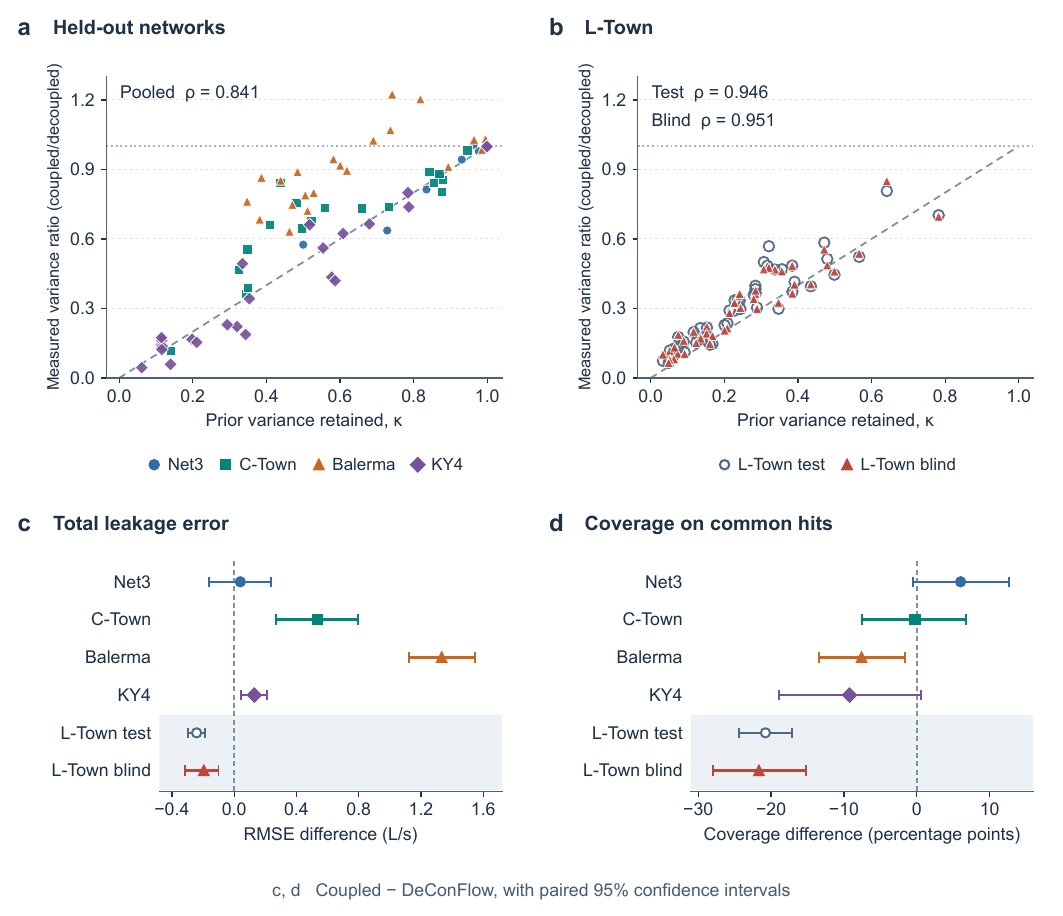}
  \caption{\textbf{Empirical verification of Proposition~\ref{prop:decomp}: coupled null-space compression and five-network paired outcomes.}
  \textbf{(a--b)}~Across all five target grids (73 unseen-graph + 48 \code{L-Town} leaks), topological prior retention $\kappa_r=(K_\ell)_{rr}$ accurately predicts empirical coupled-to-decoupled variance ratios on identical ambient draws ($\rho=0.841$ pooled; $0.946/0.951$ on \code{L-Town}).
  \textbf{(c--d)}~Paired 95\% CIs (\code{Coupled-FM} $-$ \DeConFlow): \DeConFlow\ lowers zero-shot leak RMSE on 3/4 unseen networks and raises blind \code{L-Town} common-hit coverage by $+21.7$~pp.}
  \Description{Four-panel figure plotting theoretical prior retention kappa versus empirical coupled-to-decoupled variance ratios across four unseen networks and L-Town, alongside paired 95 percent CI forest plots for total leakage RMSE and common-hit coverage.}
  \label{fig:compression}
\end{figure}

\paragraph{Verification of Proposition~\ref{prop:decomp} (Figure~\ref{fig:compression})}
FP64 numerical checks confirm Eq.~\eqref{eq:pjoint_block} to within $6.5\times 10^{-14}$ across all 20 public hydraulic networks (Appendix Table~\ref{tab:per_net}). Mean prior retention $\bar{\kappa}$ declines sharply with network size and leak density, dropping from $0.866$ on \code{Net3} to $0.414$ on \code{KY4} and \textbf{0.252} on 48-leak \code{L-Town} (minimum $0.0088$, a $113\times$ variance loss). Applying weighted coupled versus decoupled projection to identical frozen ambient draws shows that $\kappa_r$ predicts empirical per-leak variance ratios across all five target grids with Spearman $\rho = \mathbf{0.813\text{--}0.951}$ (Figure~\ref{fig:compression}a--b). In the $2\times 2$ post-hoc ablation (Table~\ref{tab:cross}, Block~ii), healthy-flow scaling accounts for the bulk of the TARP reduction, whereas leak decoupling restores leak dispersion (\code{Leak sp/R} $0.84 \to 1.01$) and lowers fault masking ($57.7\% \to 53.3\%$).

\begin{figure*}[t]
  \centering
  \includegraphics[width=0.52\textwidth]{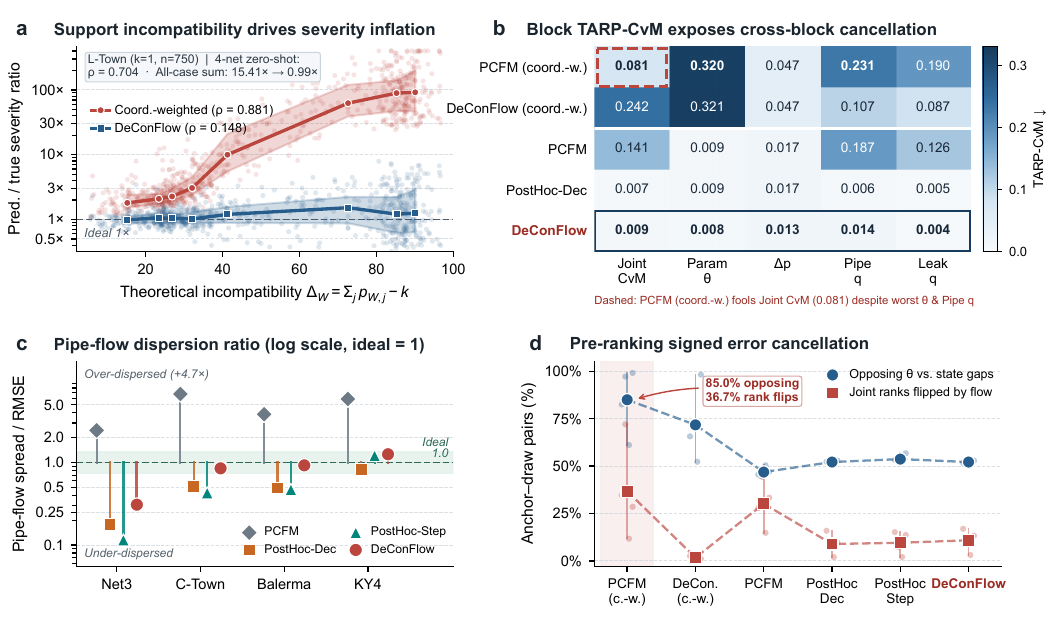}
  \caption{\textbf{Empirical verification of Proposition~\ref{prop:bias}, dispersion calibration, and pre-ranking signed error cancellation.}
  \textbf{(a)}~On single faults (\code{L-Town}, $k=1$), theoretical incompatibility $\Delta_W=\sum_j p_{W,j}-k$ drives coordinate-weighted severity inflation from $1.8\times$ to $91.7\times$ ($\rho=0.881$), whereas unbiased \DeConFlow\ stays near $1\times$ ($\rho=0.148$; 4-net $\rho=0.704$).
  \textbf{(b)}~Four-net block-wise \code{TARP-CvM}: \code{PCFM (coord.-w.)} achieves low \code{Joint CvM} ($0.081$, dashed) despite severe \code{Param $\theta$} ($0.320$) and \code{Pipe $q$} ($0.231$) miscalibration, while \DeConFlow\ calibrates every block ($0.004\text{--}0.014$).
  \textbf{(c)}~Log-scale pipe \code{sp/RMSE}: \code{PCFM} over-disperses $2.4\text{--}6.8\times$, post-hoc projections under-disperse, and \DeConFlow\ stays close to ideal $1.0$.
  \textbf{(d)}~\code{PCFM (coord.-w.)} achieves illusory joint calibration via $85.0\%$ opposing-sign block gaps ($36.7\%$ rank flips) vs.\ $10.8\%$ for \DeConFlow.}
  \Description{Four-panel calibration figure showing Proposition 2 severity inflation versus theoretical incompatibility Delta_W, block-wise TARP-CvM heatmap exposing coordinate-weighted PCFM cancellation, log-scale pipe-flow spread-to-RMSE diverging lollipop chart, and pre-ranking signed error cancellation across six methods.}
  \label{fig:calibration}
\end{figure*}

\paragraph{Four-stage causal attribution (Table~\ref{tab:cross} \& Appendix Tables~\ref{tab:per_net}--\ref{tab:e85_causal})}
Stepping incrementally from \code{Coupled-FM (FSC)} through \code{+BalLoss}, \code{+DecPrior}, and \code{+DecVel} to full \DeConFlow\ reduces four-network zero-shot leak RMSE monotonically ($2.077 \to 1.778 \to 1.707 \to 1.651 \to \mathbf{1.567}$~L/s), with \DeConFlow\ ranking best on leak RMSE, Joint/Leak TARP, ES, active-site RMSE, and 5-way coverage. Stratifying candidate sites by median $\kappa_r$ validates the predicted mechanism: on strongly compressed sites, introducing decoupled velocity (\code{+DecPrior}$\to$\code{+DecVel}) restores active dispersion from $0.78$ to $1.00$ and cuts active RMSE by $0.133$~L/s (95\% CI $[0.085, 0.176]$), whereas weakly compressed sites show no gain. Finally, replacing physical $u$-MSE with orthogonal $(w,\ell)$ supervision (\code{+DecVel}$\to$\DeConFlow) removes the hidden $e_\ell^\top L^\top L e_\ell$ penalty and yields the final calibration improvements on both the four unseen grids and \code{L-Town}.

\paragraph{Verification of Proposition~\ref{prop:bias} and multi-block calibration audit (Figure~\ref{fig:calibration}, Appendix Table~\ref{tab:t2t3})}
Stratifying coordinate-weighted versus unbiased training by fault cardinality $k \in \{1, 2\}$ confirms Eq.~\eqref{eq:prop1_incompat}: $\Delta_W$ strongly correlates with per-case severity inflation under coordinate weighting on both single faults ($\rho = 0.704\text{--}0.881$) and dual faults ($\rho = 0.501\text{--}0.534$). Switching to unbiased training removes this correlation, brings total predicted-to-true severity from $15.41\times$ back to \textbf{0.99} ($[0.95, 1.03]$), reduces Joint TARP from $0.438$ to $0.076$, and raises single-fault full-support recall by \textbf{+63.0~pp} on the four unseen grids ($+45.1$~pp on blind \code{L-Town}). Furthermore, Figure~\ref{fig:calibration}b,d exposes a general diagnostic pitfall: opposing errors across parameter and flow blocks ($85.0\%$ opposite-sign gaps, $36.7\%$ rank flips) cause miscalibrated \code{PCFM (coord.-w.)} to appear better calibrated than \code{DeConFlow (coord.-w.)} even under \code{Joint TARP-CvM} ($0.081$ vs.\ $0.242$). Per-block Pipe CvM immediately uncovers the hidden distortion ($0.231$ vs.\ $0.014$ for \DeConFlow).

\begin{table*}[t]
  \centering
  \caption{\textbf{Single-network benchmarks, ablations, and 600-case blind lockbox (3 seeds).} Top: baselines and \DeConFlow; bottom: controlled ablations. In~(a), \code{Loss}: \code{CW} = coordinate-weighted, \code{Unb.} = unbiased; \textbf{bold} = best conservation-exact model passing 3/3 bimodal \code{Dual-Pump} symmetry (\code{Graph-DDPM} re-trained with matched \code{Unb.} loss drops to 2/3). In~(b), \textbf{bold} = best conservation-exact (\cmark) in top block; \code{Cons.}: \cmark\ = exact ($8.4\times 10^{-7}$~L/s flows; $1.8\times 10^{-14}$ \code{PhiGIP-B}), \xmark\ = imbalance $0.007\text{--}51.2$~L/s (\code{Ambient FM}$^\dagger$ $0.145$, max $15.8$~L/s); $^\ddagger$\code{DDIM-250}'s lower FMR coincides with $1.50\times$ severity inflation and $1.943$ vs.\ $0.985$~L/s critical-branch flow RMSE. \code{Coupled-FM (FSC)} shares our encoder, unbiased loss, and scales; \code{Cov5}/\code{Recall}/\code{FMR} are blind-lockbox metrics. Uniform A800 latencies ($\text{batch}=1, K=64$; $^*$CPU \code{PhiGIP}; $\times$ = speedup vs.\ \code{DDIM-250}).}
  \label{tab:single}
  \scriptsize
  \setlength{\tabcolsep}{2.2pt}
  \renewcommand{\arraystretch}{0.78}
  \textbf{(a) Aircraft Fuel Manifold \code{AeroFuel-93}} (Closed manifold, $k=0$; Original 825 / Blind Lockbox 300 Base \& New Layout)\\[1.5pt]
  \begin{tabular}{lcccccccccc}
    \toprule
    Method & Loss & Orig ES $\downarrow$ & Orig TARP $\downarrow$ & Valve$\times$Pipe SW1 $\downarrow$ & Dual-Pump SW1 $\downarrow$ & Dual-Pump & Lock.~ES $\downarrow$ & Lock.~TARP $\downarrow$ & Lock.~FMR $\downarrow$ & ms \\
    \midrule
    \code{PI-GNN} & CW & 0.388 & 0.327 & 0.206 & 0.158 & 0/3 & 0.700 & 0.268 & --- & 1.17 \\
    \code{Point-Reg} & CW & 0.364 & 0.310 & 0.161 & 0.152 & 0/3 & 0.558 & 0.257 & --- & 1.48 \\
    \code{Graph-MDN} & CW & 0.298 & 0.068 & 0.137 & 0.092 & 0/3 & 0.362 & 0.164 & --- & 2.12 \\
    \code{Graph-DDPM (DDIM-20)} & Unb. & 1.255 & 0.499 & --- & --- & 0/3 & --- & --- & --- & 27.9 \\
    \code{Graph-DDPM (DDIM-250)} & Unb. & 0.304 & 0.178 & 0.134 & 0.089 & 2/3 & 0.225 & 0.224 & 0.297 & 306.3 \\
    \code{Ambient FM}$^\dagger$ & CW/Unb. & 0.292/0.287 & 0.055/0.068 & 0.062/0.145 & 0.043/0.041 & 0/3 / 0/3 & 0.208/0.196 & 0.071/0.091 & 0.381/0.283 & 35.6/38.6 \\
    \code{PCFM} (unweighted) & CW/Unb. & 0.292/0.288 & 0.032/0.042 & 0.062/0.145 & 0.043/0.041 & 0/3 / 0/3 & 0.208/0.197 & 0.057/0.077 & 0.448/0.414 & 38.0/37.5 \\
    \rowcolor{ourrow}\textbf{\DeConFlow\ (coord.-w.)} & \textbf{CW} & 0.278 & \textbf{0.016} & \textbf{0.067} & \textbf{0.042} & \textbf{3/3} & 0.167 & \textbf{0.029} & 0.260 & \textbf{43.9 (7.0$\times$)} \\
    \rowcolor{ourrow}\textbf{\DeConFlow\ (Ours)} & \textbf{Unb.} & \textbf{0.276} & 0.019 & 0.146 & 0.044 & \textbf{3/3} & \textbf{0.158} & 0.050 & \textbf{0.227} & 44.4 (6.9$\times$) \\
    \midrule
    \code{PostHoc-Dec} (terminal) & CW/Unb. & 0.291/0.287 & 0.092/0.092 & 0.062/0.145 & 0.043/0.041 & 0/3 / 0/3 & 0.205/0.192 & 0.104/0.125 & 0.454/0.410 & 36.8/37.1 \\
    \code{PostHoc-Step} (20-step) & CW/Unb. & 0.284/0.280 & 0.093/0.089 & 0.054/0.128 & 0.045/0.045 & 0/3 / 0/3 & 0.197/0.185 & 0.104/0.115 & 0.434/0.362 & 42.5/43.2 \\
    \bottomrule
  \end{tabular}

  \vspace{3pt}
  \textbf{(b) Municipal Hydraulic Network \code{L-Town}} (782 junctions, $k=48$ leaks; Original 900 / Blind Lockbox 300; \code{PI-GNN--MDN}: \code{CW}; all flow/diffusion models: \code{Unb.})\\[1.5pt]
  \begin{tabular}{lcccccccccc}
    \toprule
    Method & Cons. & Orig TARP $\downarrow$ & Lock.~ES $\downarrow$ & Lock.~TARP $\downarrow$ & L-TARP $\downarrow$ & Cov5 $\uparrow$ & Recall $\uparrow$ & Lock.~FMR $\downarrow$ & EPANET Replay $\uparrow$ & ms \\
    \midrule
    \code{PI-GNN} & \xmark & 0.323 & 0.320 & 0.306 & --- & --- & --- & --- & --- & 1.07 \\
    \code{Point-Reg} & \xmark & 0.325 & 0.357 & 0.314 & --- & --- & --- & --- & --- & 1.54 \\
    \code{Graph-MDN} & \xmark & 0.120 & 0.284 & 0.148 & --- & --- & --- & --- & --- & 1.70 \\
    \code{PhiGIP} (Dir./Bal.) & \xmark/\cmark & 0.500/0.500 & 39.6/29.6 & 0.500/0.500 & --- & --- & --- & --- & --- & 0.09/0.21$^*$ \\
    \code{Graph-DDPM (DDIM-20)} & \cmark & 0.500 & --- & --- & --- & --- & --- & --- & --- & 61.7 \\
    \code{Graph-DDPM (DDIM-250)} & \cmark & 0.260 & 0.347 & 0.287 & 0.135 & --- & 53.3\% & \textbf{25.3\%}$^\ddagger$ & --- & 715.4 \\
    \code{Ambient FM}$^\dagger$ & \xmark & 0.147 & 0.257 & 0.139 & 0.100 & --- & 63.7\%$^\dagger$ & 35.4\% & --- & 110.7 \\
    \code{PCFM} (unweighted) & \cmark & 0.176 & 0.253 & 0.150 & --- & --- & --- & 36.4\% & 63.7\% & 111.9 \\
    \code{Coupled-FM (FSC)} & \cmark & 0.113 & \textbf{0.245} & 0.092 & 0.147 & 35.7\% & 55.1\% & 32.3\% & \textbf{71.0\%} (99.4\% p.) & 113.4 \\
    \rowcolor{ourrow}\textbf{\DeConFlow\ (Ours)} & \cmark & \textbf{0.060} & 0.255 & \textbf{0.052} & \textbf{0.094} & \textbf{61.5\%} & \textbf{62.0\%} & 32.1\% & 65.3\% (98.6\% p.) & 114.1 (\textbf{6.3$\times$}) \\
    \midrule
    \code{DeConFlow (coord.-w.)} & \cmark & 0.075 & 0.280 & 0.053 & --- & --- & 25.1\% & 28.4\% & 94.3\% & 114.4 \\
    \code{PostHoc-WCoupled} & \cmark & 0.253 & 0.260 & 0.238 & 0.288 & --- & 63.7\% & 35.7\% & 63.7\% & 112.1 \\
    \code{PostHoc-UnwDec} & \cmark & 0.268 & 0.329 & 0.286 & --- & --- & --- & 33.0\% & 63.7\% & 112.1 \\
    \code{PostHoc-Dec} (terminal) & \cmark & 0.070 & 0.249 & 0.055 & 0.100 & --- & 63.7\% & 33.3\% & 63.7\% & 112.1 \\
    \code{PostHoc-Step} (20-step) & \cmark & 0.135 & 0.268 & 0.161 & --- & --- & --- & 21.6\% & 79.2\% & 115.4 \\
    \cmidrule(lr){1-11}
    \code{+BalLoss} & \cmark & 0.123 & 0.251 & 0.101 & 0.181 & 35.0\% & 53.2\% & 34.7\% & 69.9\% (99.4\% p.) & 113.9 \\
    \code{+DecPrior} & \cmark & 0.112 & 0.245 & 0.085 & 0.161 & 40.2\% & 60.2\% & 32.3\% & 70.9\% (99.5\% p.) & 119.1 \\
    \code{+DecVel} & \cmark & 0.097 & 0.259 & 0.076 & 0.122 & 52.4\% & 59.6\% & 33.0\% & 62.6\% (98.2\% p.) & 115.2 \\
    \bottomrule
  \end{tabular}
\end{table*}

\subsection{Single-Network Benchmarks, Multimodal Pumps, and Blind Lockbox}
\label{sec:single_results}

Table~\ref{tab:single} reports single-network comparisons on \code{AeroFuel-93} and \code{L-Town}, external baselines (\code{Graph-DDPM}, \code{PhiGIP}), and the 600-case blind lockbox.

\begin{figure*}[t]
  \centering
  \includegraphics[width=0.62\textwidth]{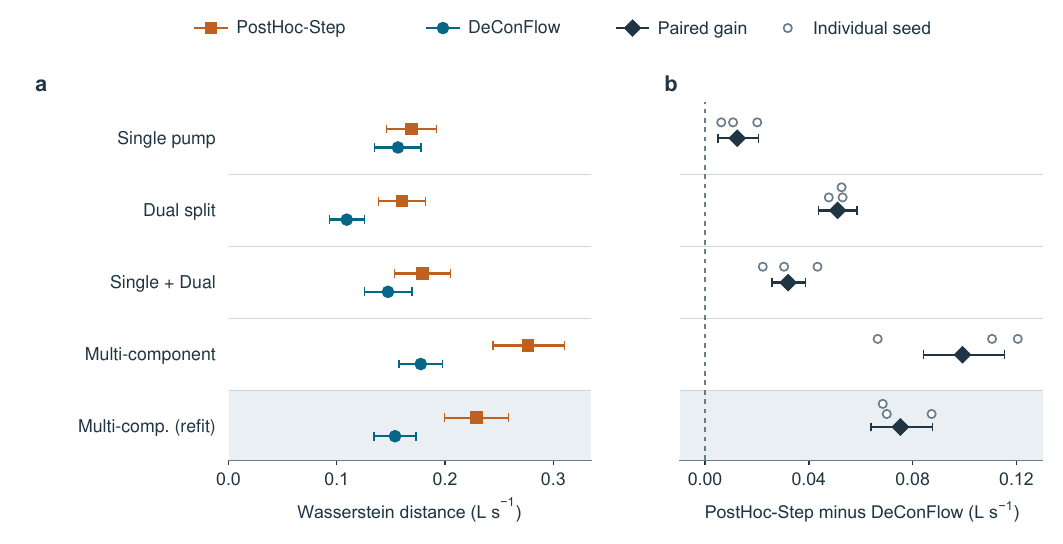}
  \caption{\textbf{Public \code{C-Town} fault-complexity progression: intrinsic \DeConFlow\ vs.\ 20-step \code{PostHoc-Step} (EPANET~2.2, 3 seeds, 32 operating points).}
  \textbf{(a)}~Mean posterior Wasserstein distance $W_1$ to the exact EPANET likelihood reference across four fault regimes plus a refit-scale control (bottom shaded band).
  \textbf{(b)}~Paired gain (\code{PostHoc-Step} $-$ \DeConFlow, 95\% CI and individual seeds): every seed is positive in every regime, widening from $-7.3\%$ on single-pump faults to $-31.9\%$ on continuous dual-pump splits and $-35.9\%$ ($-32.9\%$ after refitting flow scales) under multi-component valve and pipe coupling.}
  \Description{Two-panel forest plot comparing PostHoc-Step and intrinsic DeConFlow Wasserstein distance and paired gains across single pump, dual split, single plus dual mixture, multi-component, and refit-scale multi-component regimes on public C-Town.}
  \label{fig:ctown_complexity}
\end{figure*}

\begin{figure*}[t]
  \centering
  \includegraphics[width=0.72\textwidth]{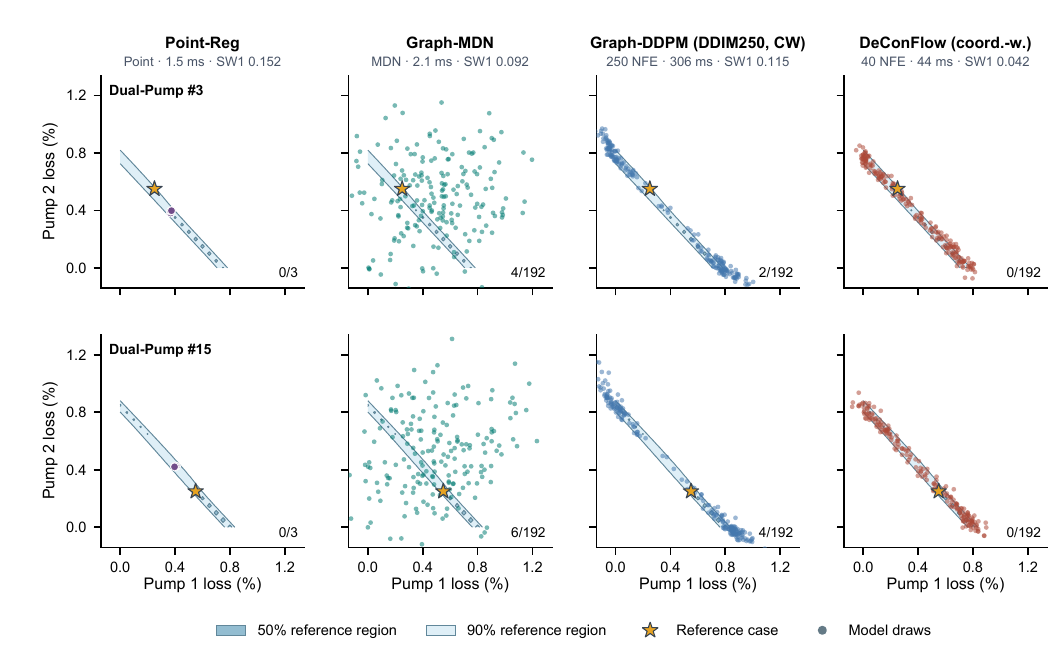}
  \caption{\textbf{Continuous 2D posterior ridge recovery on \code{AeroFuel-93} parallel \code{Dual-Pump} cases (\#3, \#15; 192 draws vs.\ 625-call contours; all four columns show matched coordinate-weighted \code{CW} models).} \code{Point-Reg} collapses to a point; \code{Graph-MDN} scatters across the domain; \code{Graph-DDPM (DDIM250, CW)} ($250$ NFE, $306$~ms) overshoots boundaries ($2\text{--}4/192$) and hollows the ridge center (\code{SW1} $=0.115$). \DeConFlow\ ($40$ NFE, $44$~ms) tracks the 50\%/90\% exact posterior region with $0/192$ out-of-bounds (\code{SW1} $=0.042$; under unbiased training, \DeConFlow\ retains a $2\times$ \code{Dual-Pump} \code{SW1} advantage over \code{DDIM-250}, $0.044$ vs.\ $0.089$, Table~\ref{tab:single}a).}
  \Description{Two-by-four scatter plot grid comparing Point-Reg, Graph-MDN, Graph-DDPM DDIM250, and DeConFlow on AeroFuel-93 dual-pump posterior ridges.}
  \label{fig:ridge_a3}
\end{figure*}

\begin{figure*}[t]
  \centering
  \includegraphics[width=0.58\textwidth]{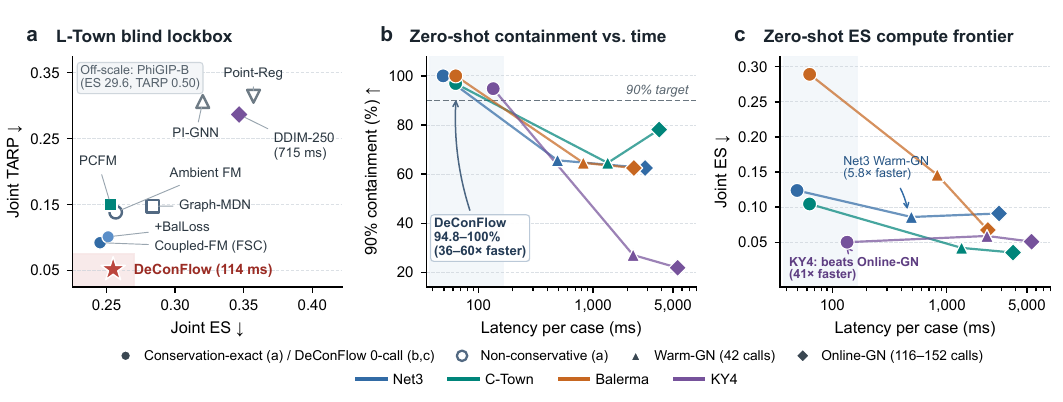}
  \caption{\textbf{\code{L-Town} lockbox accuracy--calibration Pareto and zero-shot compute frontier.}
  \textbf{(a)}~300-case blind lockbox: \DeConFlow\ ($114$~ms) attains the best calibration among conservation-exact models (\code{ES} $0.255$, \code{TARP} $0.052$; \code{DDIM-250} $715$~ms).
  \textbf{(b--c)}~Zero-shot four-network frontier ($32$ cases/net): \DeConFlow\ maintains $94.8\%\text{--}100\%$ containment ($36\text{--}60\times$ faster than \code{Online-GN}) and outperforms \code{Online-GN} on \code{KY4} ($41\times$ faster); \code{Warm-GN} outperforms \code{Online-GN} on \code{Net3} ($5.8\times$ faster).}
  \Description{Three-panel figure comparing L-Town blind lockbox Joint ES versus Joint TARP, cross-topology 90 percent containment versus latency, and cross-topology Joint ES versus latency across DeConFlow, Warm-GN, and Online-GN.}
  \label{fig:pareto}
\end{figure*}

\begin{table}[t]
  \centering
  \caption{\textbf{Why intrinsic training is necessary: three-way trade-off across Proposition~\ref{prop:decomp} deployments.} Columns summarize multimodal/coupled pumps (\code{C-Town} \code{PU1/3} / \code{AeroFuel-93} \code{SymPump} pass; \code{C-Town} multi-comp.\ $W_1$ in L/s), \code{L-Town} blind TARP (Table~\ref{tab:single}b), and 4-net pipe \code{sp/R} (ideal $=1.0$, Table~\ref{tab:cross}). Only intrinsic \DeConFlow\ satisfies all three (\cmark\ = preserved; $\triangle$ = single-pump only; \xmark\ = degraded).}
  \label{tab:trilemma}
  \scriptsize
  \setlength{\tabcolsep}{2.8pt}
  \renewcommand{\arraystretch}{0.86}
  \begin{tabular}{lccc}
    \toprule
    Prop.~\ref{prop:decomp} Deployment & Multimodal / Coupled & \code{L-Town} TARP $\downarrow$ & Pipe \code{sp/R} \\
    \midrule
    \code{PostHoc-Dec} (terminal) & \xmark\ ($0/3$, $0/3$) & \cmark\ (0.055) & \xmark\ (0.50) \\
    \code{PostHoc-Step} (20-step) & $\triangle$\ ($3/3$, $0/3$; $0.277$) & \xmark\ (0.161) & \xmark\ (0.56) \\
    \rowcolor{ourrow}\textbf{\DeConFlow\ (Intrinsic)} & \textbf{\cmark\ ($3/3$, $3/3$; $0.178$)} & \textbf{\cmark\ (0.052)} & \textbf{\cmark\ (0.84)} \\
    \bottomrule
  \end{tabular}
\end{table}

\begin{table*}[t]
  \centering
  \caption{\textbf{Public \code{C-Town} parallel-pump multimodality and fault-complexity benchmarks (EPANET~2.2, isolated single-net training, 3 seeds, 20 sensors).} Parallel pump pairs \code{PU1/PU3} and \code{PU6/PU7} share identical curves under sparse pressure sensing (nominal \code{PU1/PU3} inter-fault normalized pressure gap $2.2\times 10^{-4}$ vs.\ $6.55$ vs.\ healthy; equal-prior posterior $50.002\%/49.998\%$). Panels~(a--b): nominal $0.5\%$ speed-drop case (middle-third valley mass on \code{PU1/PU3}: EPANET ref.\ $0.42\%$, \DeConFlow\ $1.04\%$, \code{PostHoc-Step} $3.65\%$, \code{Ambient FM} $10.16\%$, \code{PostHoc-Dec} $40.10\%$) and 64 varied cases ($32$ demand/speed pairs $\times 2$ pump pairs, $192$ seed-cases). Panel~(c): fault-complexity progression comparing 20-step \code{PostHoc-Step} against intrinsic \DeConFlow\ (both exact to $\sim 10^{-16}$~L/s mass balance) across single-pump, continuous dual-pump split, 50/50 single+dual mixture, multi-component (+valve leakage and pipe resistance), and refit-scale multi-component controls (4,000-resample paired 95\% CIs over the 32 operating points; all 3 seeds improve in every regime).}
  \label{tab:e10_ctown}
  \scriptsize
  \setlength{\tabcolsep}{2.7pt}
  \renewcommand{\arraystretch}{0.80}
  \textbf{(a) Nominal Parallel-Pump Cases (\code{PU1/PU3} and \code{PU6/PU7}, 3 Seeds) \quad \& \quad (b) 64 Varied Single-Pump Cases (192 Seed-Cases)}\\[1.5pt]
  \begin{tabular}{lcccc|cccccc}
    \toprule
    Method & \code{PU1/3} Pass & Both-In & \code{PU1} $W_1$ $\downarrow$ & \code{PU6} $W_1$ $\downarrow$ & 64-Case Pass $\uparrow$ & 2-In Pass $\uparrow$ & Opp.-Sign $\uparrow$ & Mean $W_1$ (L/s) $\downarrow$ & Mass RMS (L/s) & $\Delta W_1$ (\code{Ours}$-$Base) [95\% CI] \\
    \midrule
    \code{Ambient FM} (unproj.) & 3/3 & 1/3 & 0.1201 & 0.0793 & 95.8\% (184/192) & 92.7\% & 66.5\% & 0.2013 & $0.1065$ (max $\approx 5$) & $-0.0449\ [-0.0610,-0.0300]$ \\
    \code{PCFM} (unw.\ end) & 1/3 & 0/3 & 0.1825 & 0.1083 & 84.9\% (163/192) & 71.4\% & 75.9\% & 0.3421 & $1.95\times 10^{-16}$ & $-0.1857\ [-0.2201,-0.1520]$ \\
    \code{PostHoc-Dec} (w.\ end) & 0/3 & 0/3 & 0.2350 & 0.1074 & 81.2\% (156/192) & 72.4\% & 70.5\% & 0.4157 & $2.58\times 10^{-16}$ & $-0.2592\ [-0.3046,-0.2147]$ \\
    \code{PostHoc-Step} (20-step) & \textbf{3/3} & \textbf{3/3} & 0.0999 & \textbf{0.0680} & 95.8\% (184/192) & 94.8\% & 97.9\% & 0.1688 & $2.60\times 10^{-16}$ & $-0.0124\ [-0.0206,-0.0049]$ \\
    \textbf{\DeConFlow\ (Intrinsic)} & \textbf{3/3} & \textbf{3/3} & \textbf{0.0718} & 0.0812 & \textbf{96.9\%} (186/192) & \textbf{95.3\%} & \textbf{98.8\%} & \textbf{0.1565} & $2.62\times 10^{-16}$ & \emph{ref.\ (3/3 seeds improve vs.\ Step)} \\
    \bottomrule
  \end{tabular}

  \vspace{3pt}
  \textbf{(c) Fault-Complexity Progression vs.\ 20-Step \code{PostHoc-Step} (\code{C-Town}, 3 Seeds; Positive $\Delta W_1 = \text{\code{Step}} - \text{\DeConFlow}$ Favors Intrinsic Training)}\\[1.5pt]
  \begin{tabular}{lcccccc}
    \toprule
    Fault Regime (Public \code{C-Town}) & \code{PostHoc-Step} $W_1$ $\downarrow$ & \DeConFlow\ $W_1$ $\downarrow$ & $\Delta W_1$ (L/s) [95\% CI] & Rel.\ Drop & Mid-Third Mass (Ref / Step / \DeConFlow) & Posterior Std (Ref / Step / \DeConFlow) \\
    \midrule
    Single pump (bimodal) & 0.1688 & \textbf{0.1565} & $+0.0124\ [0.0049, 0.0206]$ & $-7.3\%$ & 0.56\% / 2.21\% / \textbf{1.43\%} & 1.285 / 1.234 / \textbf{1.267} \\
    Dual split (continuous ridge) & 0.1603 & \textbf{0.1092} & $+0.0511\ [0.0437, 0.0585]$ & \textbf{$-31.9\%$} & 34.88\% / 45.22\% / \textbf{35.56\%} & 0.737 / 0.595 / \textbf{0.723} \\
    Single + Dual (50/50 mixture) & 0.1793 & \textbf{0.1473} & $+0.0320\ [0.0258, 0.0388]$ & $-17.9\%$ & 17.75\% / 21.59\% / \textbf{18.49\%} & 1.043 / 0.938 / \textbf{1.013} \\
    Multi-component (+valve/pipe) & 0.2767 & \textbf{0.1775} & $+0.0992\ [0.0842, 0.1154]$ & \textbf{$-35.9\%$} & 20.17\% / 31.43\% / \textbf{20.73\%} & 1.049 / 0.808 / \textbf{1.022} \\
    Multi-component (refit scale) & 0.2291 & \textbf{0.1538} & $+0.0753\ [0.0640, 0.0877]$ & \textbf{$-32.9\%$} & \multicolumn{2}{c}{\textit{Scale-sensitivity control (CRPS $0.6592 \to 0.6332$~L/s on multi-comp.)}} \\
    \bottomrule
  \end{tabular}
\end{table*}

\paragraph{Why intrinsic conservation training matters on multimodal and coupled faults (Tables~\ref{tab:trilemma}--\ref{tab:e10_ctown}, Figure~\ref{fig:ctown_complexity}, Appendix Figures~\ref{fig:e10_ctown}--\ref{fig:ctown_densities})}
Applying Proposition~\ref{prop:decomp} post-hoc forces a sharp three-way trade-off (Table~\ref{tab:trilemma}): terminal projection (\code{PostHoc-Dec}) keeps low \code{L-Town} TARP ($0.055$) but collapses multimodal pumps ($0/3$) and pipe dispersion (\code{sp/R} $0.50$); 20-step projection (\code{PostHoc-Step}) rescues single-pump peaks on \code{C-Town} ($3/3$) but triples \code{L-Town} TARP ($0.161$), fails on \code{AeroFuel-93} ($0/3$), still under-disperses pipes ($0.56$), and distorts multi-component posteriors ($W_1$ $0.277$ vs.\ $0.178$~L/s); only intrinsic \DeConFlow\ simultaneously preserves multimodal and coupled-fault shapes ($3/3$ on both domains), calibrated \code{L-Town} TARP ($0.052$), and healthy pipe dispersion ($0.84$).

Specifically, on our isolated public \code{C-Town} parallel-pump benchmark (\code{PU1/PU3} and \code{PU6/PU7}, 64 varied cases across 3 seeds, Table~\ref{tab:e10_ctown}a--b), \code{PostHoc-Dec} collapses \code{PU1/PU3} bimodality ($0/3$ vs.\ $3/3$), placing $40.1\%$ spurious mass in the valley between modes versus $0.42\%$ for the exact EPANET reference and $1.04\%$ for \DeConFlow; across all 64 cases, \DeConFlow\ raises pass rate by \textbf{+15.6~pp} ($96.9\%$ vs.\ $81.2\%$) and cuts posterior $W_1$ by \textbf{2.66$\times$} ($0.1565$ vs.\ $0.4157$~L/s). Escalating fault complexity against 20-step \code{PostHoc-Step} (Table~\ref{tab:e10_ctown}c, Figure~\ref{fig:ctown_complexity}) widens \DeConFlow's $W_1$ reduction from \textbf{7.3\%} on single-pump faults to \textbf{31.9\%} on continuous dual-pump splits ($0.1092$ vs.\ $0.1603$~L/s) and \textbf{35.9\%} under multi-component valve and pipe coupling ($0.1775$ vs.\ $0.2767$~L/s; \textbf{32.9\%} after refitting flow scales, with ground-truth CRPS improving from $0.6592$ to $0.6332$~L/s). Mixing single and dual faults narrows the gap to $17.9\%$, confirming that continuous compensation ridges and multi-component coupling---where repeated projection pinches posterior width ($0.808$ vs.\ $1.049$ ref.\ and $1.022$ \DeConFlow) and piles mass into the center ($31.4\%$ vs.\ $20.2\%$ ref.)---are the root failure modes.

\paragraph{Continuous 2D posterior ridges and tight coupling on \code{AeroFuel-93} (Table~\ref{tab:single}a, Figure~\ref{fig:ridge_a3})}
Figure~\ref{fig:ridge_a3} visualizes continuous 2D \code{Dual-Pump} posterior ridges against exact 625-call contours: \code{Point-Reg} collapses to a single point, \code{Graph-MDN} scatters broadly, and 250-step \code{Graph-DDPM} ($306$~ms) hollows the ridge interior while overshooting physical bounds, whereas \DeConFlow\ ($44$~ms, $7\times$ faster) tracks the $50\%/90\%$ bands cleanly with $0/192$ boundary violations. On symmetric dual-pump cases (\code{SymPump}), all 24 extrinsic runs---including \code{PostHoc-Step}---fail $0/3$, whereas intrinsic \DeConFlow\ passes every seed with $2.5\text{--}3.6\times$ lower blind TARP and halved fault masking.

\paragraph{Causal gains and dispersion--aggregation trade-off on \code{L-Town} (Table~\ref{tab:single}b)}
Under \code{L-Town}'s severe $113\times$ worst-case coupled compression, post-hoc \code{PostHoc-WCoupled} and \code{PostHoc-UnwDec} degrade blind TARP above $0.23$, while \code{PostHoc-Step} triples it to $0.161$. Along our intrinsic causal ladder (\code{+BalLoss} $\to$ \code{+DecPrior} $\to$ \code{+DecVel} $\to$ \DeConFlow), blind Joint and Leak TARP halve monotonically ($0.101 \to \mathbf{0.052}$ and $0.181 \to \mathbf{0.094}$) and 5-way single-leak coverage rises by \textbf{+26.5~pp} ($35.0\% \to \mathbf{61.5\%}$; $+25.8$~pp over \code{Coupled-FM}), alongside the lowest active-site RMSE, highest recall, and lowest FMR among conservation-exact models. Decomposing aggregate leak MSE (Appendix Table~\ref{tab:e85_causal}) explains why coupled variants report slightly lower aggregate leak RMSE ($0.724\text{--}0.741$ vs.\ $0.936$~L/s): $89.9\%$ of the \code{+DecPrior}$\to$\code{+DecVel} shift stems from reduced cross-leak error cancellation while per-leak error stays unchanged. Thus \code{+DecPrior} offers the tightest aggregate sum, whereas full \DeConFlow\ delivers calibrated per-leak coverage and zero-shot generalization.

\begin{table*}[t]
  \centering
  \caption{\textbf{Zero-retraining hydraulic misspecification on \code{L-Town} (300 blind cases, 3 seeds; nominal inputs only).} Panel~(a) compares \DeConFlow\ / \code{Coupled-FM} / \code{PCFM} across all six hydraulic regimes (\textbf{bold} = best in triplet; \code{Leak sp/R}: closest to $1.0$; parentheses: \DeConFlow\ MedAE in L/s). Panel~(b) expands severe structural roughness ($\pm 20\%$) and global demand drift ($\pm 10\%$, static ref.) across all five conservation-exact methods---explicitly including \code{PostHoc-Dec} and \code{PostHoc-WCoupled}---together with paired degradation contrasts $\Delta\Delta$ relative to nominal (non-conservative \code{Ambient FM}/\code{Graph-MDN} and full 95\% CIs in Appendix Table~\ref{tab:e9_full}).}
  \label{tab:robust}
  \scriptsize
  \setlength{\tabcolsep}{2.3pt}
  \renewcommand{\arraystretch}{0.80}
  \textbf{(a) Six Hydraulic Regimes (\DeConFlow\ / \code{Coupled-FM} / \code{PCFM})}\\[1.5pt]
  \begin{tabular}{lcccccccc}
    \toprule
    Hydraulic Regime (\code{L-Town}, $N=300$) & J-TARP $\downarrow$ & L-TARP $\downarrow$ & Tot.\ Cov90 (\%) $\uparrow$ & Cov5 (\%) $\uparrow$ & Leak sp/R & Recall (\%) $\uparrow$ & Act.\ RMSE $\downarrow$ & Tot.\ RMSE (MedAE) $\downarrow$ \\
    \midrule
    Nominal (Gauss $0.10$~m) & \textbf{0.052}/0.092/0.150 & \textbf{0.094}/0.147/0.258 & \textbf{88.3}/79.3/70.3 & \textbf{61.5}/35.7/14.9 & \textbf{0.90}/0.77/0.58 & 62.0/55.1/\textbf{63.7} & \textbf{2.13}/2.14/2.17 & 0.94 (0.37)/\textbf{0.74}/0.77 \\
    Roughness $\pm 10\%$ & \textbf{0.175}/0.205/0.253 & \textbf{0.069}/0.100/0.220 & \textbf{87.6}/58.7/52.8 & \textbf{58.0}/39.6/15.3 & \textbf{0.94}/0.79/0.60 & 57.7/48.6/\textbf{59.8} & \textbf{2.14}/2.15/2.18 & 1.11 (0.58)/\textbf{0.94}/0.98 \\
    Roughness $\pm 20\%$ & \textbf{0.165}/0.193/0.230 & 0.074/\textbf{0.034}/0.136 & \textbf{85.8}/39.0/35.7 & \textbf{50.9}/34.5/24.2 & \textbf{1.03}/0.87/0.66 & \textbf{52.0}/35.9/51.6 & \textbf{2.14}/2.15/2.19 & 1.88 (0.88)/1.66/\textbf{1.65} \\
    Nodal Demand $\pm 10\%$ & \textbf{0.142}/0.171/0.234 & \textbf{0.095}/0.153/0.261 & \textbf{87.8}/76.3/69.3 & \textbf{58.2}/34.4/16.2 & \textbf{0.90}/0.77/0.58 & 61.2/55.2/\textbf{61.8} & \textbf{2.13}/2.14/2.17 & 0.95 (0.40)/\textbf{0.76}/0.79 \\
    Global Drift $\pm 10\%$ (static ref.) & \textbf{0.147}/0.186/0.217 & \textbf{0.061}/0.118/0.182 & \textbf{73.0}/31.8/26.9 & \textbf{39.3}/21.5/14.4 & \textbf{0.96}/0.81/0.64 & 46.2/37.0/\textbf{49.2} & \textbf{2.23}/\textbf{2.23}/2.24 & 2.64 (1.26)/\textbf{2.24}/2.35 \\
    Global Drift $\pm 10\%$ (matched ref.) & \textbf{0.226}/0.245/0.276 & \textbf{0.085}/0.141/0.253 & \textbf{86.6}/77.2/69.1 & \textbf{59.9}/34.3/13.4 & \textbf{0.91}/0.78/0.59 & 61.4/55.7/\textbf{62.9} & \textbf{2.13}/\textbf{2.13}/2.17 & 1.62 (0.39)/\textbf{0.77}/0.80 \\
    \bottomrule
  \end{tabular}

  \vspace{3pt}
  \textbf{(b) All Five Conservation-Exact Methods Under Severe Mismatch and Paired Degradation vs.\ \DeConFlow\ ($\Delta\Delta = \text{Base} - \text{Ours}$; $^*$: 95\% CI excludes 0)}\\[1.5pt]
  \begin{tabular}{lccccccc}
    \toprule
    Conservation-Exact Method & Rough.\ $\pm 20\%$ J-TARP $\downarrow$ & Rough.\ Cov90 $\uparrow$ & Rough.\ Recall $\uparrow$ & Drift J-TARP $\downarrow$ & Drift Cov90 $\uparrow$ & Drift L-TARP $\downarrow$ & Rough.\ $\pm 20\%$ $\Delta\Delta$ES / $\Delta\Delta$J-TARP / $\Delta\Delta$Cov90 \\
    \midrule
    \rowcolor{ourrow}\textbf{\DeConFlow\ (Ours)} & \textbf{0.165} & 85.8\% & \textbf{52.0\%} & \textbf{0.147} & 73.0\% & \textbf{0.061} & \emph{ref.\ (Match$-$Static: $+13.6^*$~pp Cov90, $+15.2^*$~pp Recall)} \\
    \code{PostHoc-Dec} (Prop.~\ref{prop:decomp} term.) & 0.184 & \textbf{87.0\%} & 51.6\% & 0.149 & \textbf{73.1\%} & 0.070 & \textbf{$+0.0063^*$ / $+0.0170^*$} / $+4.4^*$~pp ($\pm 10\%$: $+0.0039^*$/$+0.0121^*$) \\
    \code{Coupled-FM (FSC)} & 0.193 & 39.0\% & 35.9\% & 0.186 & 31.8\% & 0.118 & \textbf{$+0.0131^*$} / $-0.0122$ / \textbf{$-37.8^*$~pp} ($\Delta\Delta$Recall \textbf{$-9.2^*$~pp}) \\
    \code{PCFM} (unweighted coupled) & 0.230 & 35.7\% & 51.6\% & 0.217 & 26.9\% & 0.182 & \textit{Unweighted projection collapses Cov90 to $26.9\%\text{--}35.7\%$} \\
    \code{PostHoc-WCoupled} & 0.333 & 24.7\% & 51.6\% & 0.279 & 20.7\% & 0.212 & \textit{Weighted coupled projection collapses Cov90 to $20.7\%\text{--}24.7\%$} \\
    \bottomrule
  \end{tabular}
\end{table*}

\paragraph{Comparisons against diffusion, spectral baselines, and blind lockbox (Figure~\ref{fig:pareto}a)}
On one A800 GPU, \DeConFlow\ adds only $+0.6\%$ latency over \code{Coupled-FM} and $+3.1\%$ over \code{Ambient FM} on \code{L-Town}, while running \textbf{6.3--6.9$\times$ faster} than \code{DDIM-250} ($44$ vs.\ $306$~ms on \code{AeroFuel-93}; $114$ vs.\ $715$~ms on \code{L-Town}). Re-training \code{Graph-DDPM} under the identical unbiased loss confirms that \DeConFlow\ maintains large paired advantages on both networks (all ES/TARP 95\% CIs exclude zero): on \code{AeroFuel-93}, \DeConFlow\ lowers blind ES ($0.158$ vs.\ $0.225$) and TARP by \textbf{4.5$\times$} ($0.050$ vs.\ $0.224$; $9.2\times$ on original test), sharpens \code{Dual-Pump} ridges $2.0\times$ (\code{SW1} $0.044$ vs.\ $0.089$; \code{Valve$\times$Pipe} $0.146$ vs.\ $0.134$), and passes $3/3$ \code{SymPump} seeds where unbiased \code{DDIM-250} drops to $2/3$ (with lower $W_1$ under the joint single+dual training prior, $1.12$ vs.\ $1.55$~mL/s). On \code{L-Town}, \DeConFlow\ lowers blind ES ($0.255$ vs.\ $0.347$) and TARP by \textbf{5.5$\times$} ($0.052$ vs.\ $0.287$), raises recall by $+8.7$~pp ($62.0\%$ vs.\ $53.3\%$), and avoids \code{DDIM-250}'s $1.50\times$ severity inflation ($0.99\times$ vs.\ $1.50\times$) and $2\times$ larger critical-branch flow RMSE ($0.985$ vs.\ $1.943$~L/s, which artificially reduces \code{DDIM-250}'s FMR). At an equal 40-NFE budget (\code{DDIM-40}), diffusion collapses on both domains (\code{AeroFuel-93} ES $0.595$ / TARP $0.452$; \code{L-Town} ES $0.624$ / TARP $0.492$, recall $30.7\%$). Spectral \code{PhiGIP-B} suffers $92.0\%$ FMR and $1.9\%$ Top-1 accuracy (vs.\ $23.8\%$ and $22.8\%$ for \DeConFlow). Across all 600 blind lockbox cases, \DeConFlow\ exhibits zero generalization gap relative to standard test splits.

\subsection{Hydraulic Misspecification, Exact Solvers, and Operational Utility}
\label{sec:solvers}

\begin{figure*}[t]
  \centering
  \includegraphics[width=0.72\textwidth]{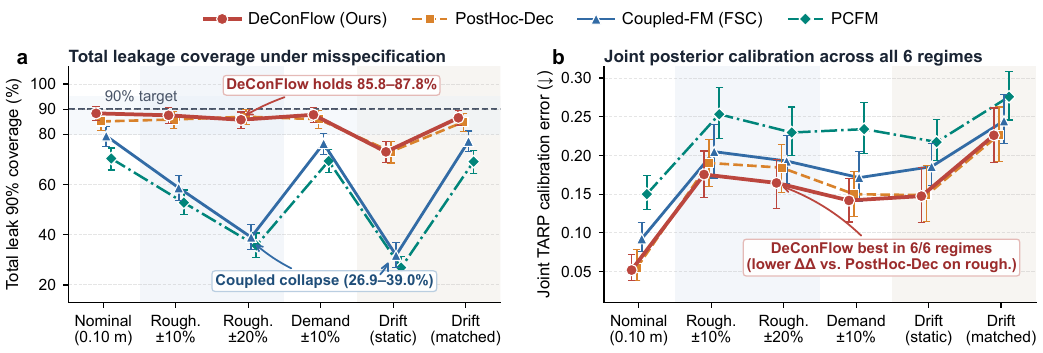}
  \caption{\textbf{Zero-retraining hydraulic misspecification on \code{L-Town} (300 blind cases, 3 seeds, 95\% paired CIs; nominal inputs only).}
  \textbf{(a)}~Total leakage 90\% interval coverage: coupled baselines (\code{Coupled-FM}, \code{PCFM}) collapse to $26.9\%\text{--}39.0\%$ under $\pm 20\%$ pipe roughness and static global drift due to $K_\ell$ shrinkage, whereas \DeConFlow\ sustains $85.8\%\text{--}87.8\%$ across roughness and matched-demand shifts.
  \textbf{(b)}~Joint TARP calibration error: \DeConFlow\ achieves the lowest error across all six regimes, degrading significantly less than \code{PostHoc-Dec} under structural roughness mismatch ($\Delta\Delta\text{J-TARP}=+0.0121/+0.0170$, Table~\ref{tab:robust}b).}
  \Description{Two-panel line-and-error-bar chart comparing DeConFlow, PostHoc-Dec, Coupled-FM, and PCFM across six hydraulic misspecification regimes on total leakage 90 percent coverage and Joint TARP calibration error.}
  \label{fig:robustness}
\end{figure*}

\paragraph{Zero-retraining hydraulic misspecification (Table~\ref{tab:robust}, Figure~\ref{fig:robustness}, Appendix Table~\ref{tab:e9_full})}
Without retraining, we perturb the 300 blind \code{L-Town} cases across five out-of-distribution hydraulic regimes (holding nominal model inputs fixed): pipe roughness $\pm 10\%/\pm 20\%$, independent nodal demands $\pm 10\%$, and global $\pm 10\%$ demand drift evaluated with static versus matched reference baselines. Across all six regimes, \DeConFlow\ outperforms \code{Coupled-FM} and \code{PCFM} on Joint TARP, total leak coverage, \code{Cov5}, leak dispersion (\code{sp/R} $0.90\text{--}1.03$), and active-site RMSE, and wins 5/6 regimes on Leak TARP. Most notably, \DeConFlow\ sustains \textbf{85.8\%--87.8\%} total leak coverage across roughness and matched-demand perturbations where \code{Coupled-FM} and \code{PCFM} collapse to \textbf{31.8\%--58.7\%} and \textbf{26.9\%--52.8\%} because of $K_\ell$ over-shrinkage. At $\pm 20\%$ roughness, \DeConFlow\ leads \code{Coupled-FM} in exact recall by \textbf{+16.1~pp} ($52.0\%$ vs.\ $35.9\%$), and under global demand drift, matched baseline differencing restores recall by $+15.2$~pp ($46.2\% \to 61.4\%$, median error $0.39$~L/s). Against \code{PostHoc-Dec} (Table~\ref{tab:robust}b, full 7-method CIs in Appendix Table~\ref{tab:e9_full}), \DeConFlow\ achieves the lowest Joint TARP ($0.165$ vs.\ $0.184$) and highest recall ($52.0\%$ vs.\ $51.6\%$) at $\pm 20\%$ roughness and degrades significantly less under both $\pm 10\%$ and $\pm 20\%$ structural roughness mismatch ($\Delta\Delta\text{ES} = +0.0039/+0.0063$, $\Delta\Delta\text{J-TARP} = +0.0121/+0.0170$, all 95\% CIs $>0$), while avoiding \code{Coupled-FM}'s sharp coverage and recall collapse ($\Delta\Delta\text{Cov90} = -19.9/-37.8$~pp under roughness and $-32.2$~pp under drift; $\Delta\Delta\text{Recall} = -9.2$~pp).

\paragraph{Exact solvers, warm-starting, and operational boundaries (Figure~\ref{fig:pareto}b--c, Appendix Tables~\ref{tab:solvers}--\ref{tab:stageb}, Figures~\ref{fig:sampling}, \ref{fig:decisions})}
On concurrent dual faults in \code{L-Town}, an offline 4,200-run simulation library (\code{Offline-Bayes}) degenerates to median $\text{ESS} = 3.12$, underperforming \DeConFlow\ on both ES and TARP. Against online multi-start Gauss--Newton (\code{Online-GN}, $116\text{--}152$ simulator calls), \DeConFlow\ runs \textbf{36--60$\times$ faster}, maintains $94.8\%\text{--}100\%$ containment (vs.\ $21.9\%\text{--}78.1\%$), and outperforms \code{Online-GN} on 959-node \code{KY4} ($41\times$ faster); warm-starting Gauss--Newton from \DeConFlow\ draws (\code{Warm-GN}, $\le 42$ calls) outperforms \code{Online-GN} on \code{Net3} ($5.8\times$ faster). Operationally, \DeConFlow's $90\%$ search sets save \textbf{339~m} of pipe inspection with $+29$~pp higher containment than \code{PhiGIP-B}, and increasing candidate count from $K=64$ to $512$ lifts four-network recall from $69.8\%$ to $95.3\%$. Finally, two boundary experiments clarify scope: validation-only logit-bounded screening achieved $99.25\%$ replay but degraded calibration and \code{AeroFuel-93} bimodality (rejected by our preregistered stop rule), while sequential fault BALD improves Top-1 accuracy by $+5.0$~pp and breaks pump symmetry on tightly coupled \code{AeroFuel-93} while matching nearest-branch placement on large sparse water grids.

\section{Related Work}
\label{sec:related}

\paragraph{Physics-Constrained Generative Models and Network Diagnostics}
Recent work enforces physical constraints in generative models through residual or Pareto training (\code{PIDM}, \code{PBFM})~\cite{bastek2025pidm,baldan2026pbfm}, constrained sampling (\code{PCFM}, \code{CCFM}, \code{SG-Diff}, \code{FlightGen})~\cite{utkarsh2025pcfm,liang2026ccfm,li2026sgdiff,zhang2026flightgen}, fine-tuning (\code{PC-FT})~\cite{tauberschmidt2026pcft}, graph curl parameterizations (\code{PIFM-GN})~\cite{song2026pifmgn}, measurement-space splits (\code{FlowPET})~\cite{zhang2026flowpet}, weighted null-space maps (\code{NSFM}, \code{FSC}/\code{PACE}, \code{MRes-PIFM})~\cite{zhao2026nsfm,wang2026fsc,wang2026pace,yang2026mrespifm}, and hierarchical reconciliation~\cite{wickramasuriya2019mint,panagiotelis2023reconciliation}. Unlike known-right-hand-side formulations, our sinks $\ell$ are jointly inferred targets in $Au + B\ell = 0$, where Proposition~\ref{prop:decomp} reveals coupled compression $K_\ell = (I_k + L^\top L)^{-1}$. In network diagnostics, prior methods address Bayesian localization~\cite{mucke2023digitaltwin}, active isolation~\cite{vanlagen2023active}, transferable GNNs~\cite{kerimov2024transferable}, spectral flow reconstruction (\code{PhiGIP})~\cite{man2026phigip}, neural operators~\cite{cai2026pcno}, multi-leak GNNs~\cite{ajoodani2026multileak}, verifiable abstention~\cite{mu2026abstention}, grid diffusion (\code{GridDiffuser})~\cite{zheng2026griddiffuser}, water benchmarks (\code{DiTEC-WDN})~\cite{truong2025ditecwdn}, differentiable hydraulics~\cite{mu2026jaxgga}, and amortized experimental design~\cite{foster2021dad,bracher2026jadai}. \DeConFlow\ unifies sparse fault support, severity, pressure, and exact flow inversion zero-shot across unseen topologies.

\paragraph{Weighted Flow Matching and Posterior Calibration}
Flow Matching~\cite{lipman2023flow} and \code{FMPE}~\cite{wildberger2023fmpe} yield straighter transport paths than score diffusion~\cite{huang2024diffusionpde,bastek2025pidm}. Scalar reward or decision weighting~\cite{fan2025rewardfm,xie2026dwfm} tilts flows toward a valid reweighted distribution, while target-dependent coordinate or regional weighting is used in sparse graph reconstruction, heatmap regression, and video flow matching~\cite{wang2016sdne,wang2019adaptivewing,huang2026nostos}; Proposition~\ref{prop:bias} shows that when the sparse support itself is unknown, \emph{coordinate-wise} active/inactive weighting breaks fixed-$k$ marginal realizability ($\sum_j p_{W,j} > k$). For posterior calibration, \code{TARP}~\cite{lemos2023tarp} and \code{TARP-CvM}~\cite{remy2026tarpcvm} guard against cancellation across random anchors; our multi-block audit complements~\cite{remy2026tarpcvm} by showing that \emph{pre-ranking cross-block cancellation} can deceive even \code{Joint TARP-CvM}.

\section{Limitations and Conclusion}
\label{sec:conclusion}

\paragraph{Limitations, practical guidance, and reproducibility}
While Table~\ref{tab:robust} confirms zero-retraining robustness under $\pm 10\text{--}20\%$ pipe roughness and demand perturbations, our formulation assumes calibrated Gaussian sensor noise and single-window differential pressure baselines. Handling unmodeled sensor outliers or multi-season operational drift with pre-existing unresolved leaks requires standard outlier filtering and online baseline tracking, and combining hard lower bounds with unbiased posterior density on \code{L-Town} remains open. Practically, post-hoc decoupling (\code{PostHoc-Dec}) suffices for aggregate leakage estimates on weakly multimodal grids, whereas intrinsic \DeConFlow\ is required for calibrated pipe dispersion (\code{sp/R} $0.84$ vs.\ $0.50$), structural roughness robustness, and sharp multimodal or coupled-fault posteriors (public \code{C-Town} $-7.3\%$ to $-35.9\%$ / $-32.9\%$ refit-scale $W_1$ vs.\ 20-step projection, and \code{AeroFuel-93}). Releasing all 20 public hydraulic networks, splits, checkpoints, and verification scripts (Appendix~\ref{sec:appendix}) reproduces \emph{all core findings}---Propositions~\ref{prop:decomp}--\ref{prop:bias}, zero-shot transfer, causal ablations, hydraulic misspecification, pipe-dispersion recovery, and public \code{C-Town} parallel-pump multimodality and multi-component complexity---with proprietary \code{AeroFuel-93} providing supplementary aerospace validation.

\paragraph{Conclusion}
We studied conservation-exact generative inversion for sparse component faults and unknown diagnostic sinks on physical networks. We derived the exact block decomposition of coupled null-space projection, proving anisotropic sink compression $K_\ell = (I_k + L^\top L)^{-1}$ and resolving it via leak-decoupled flow matching (\DeConFlow, Proposition~\ref{prop:decomp}), alongside a formal diagnosis of sparse coordinate-weighting and multi-block calibration pitfalls (Proposition~\ref{prop:bias}). Experiments across 21 real networks and a 600-case blind lockbox demonstrate strong calibration, zero-shot transfer, misspecification robustness, and $6\text{--}60\times$ inference speedups over diffusion and online solvers.

\clearpage
\bibliographystyle{ACM-Reference-Format}
\bibliography{references}

\clearpage
\appendix
\setlength{\dblfloatsep}{3.0pt plus 1pt minus 1pt}
\setlength{\dbltextfloatsep}{3.5pt plus 1pt minus 1pt}
\renewcommand{\thetable}{A\arabic{table}}
\setcounter{table}{0}
\renewcommand{\thefigure}{A\arabic{figure}}
\setcounter{figure}{0}

\section{Supplementary Audits and Tables}
\label{sec:appendix}

\begin{figure*}[t]
  \centering
  \includegraphics[width=0.64\textwidth]{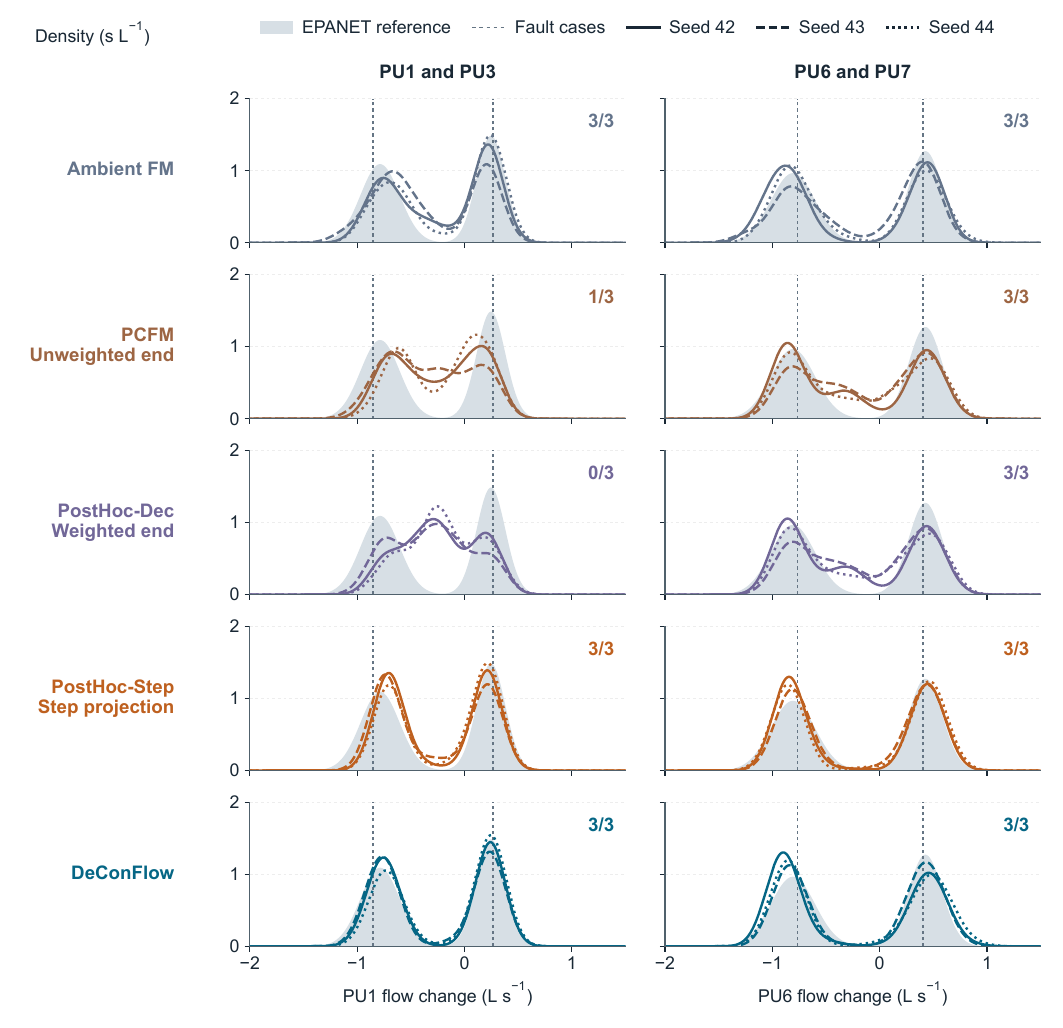}\\[4pt]
  \includegraphics[width=0.64\textwidth]{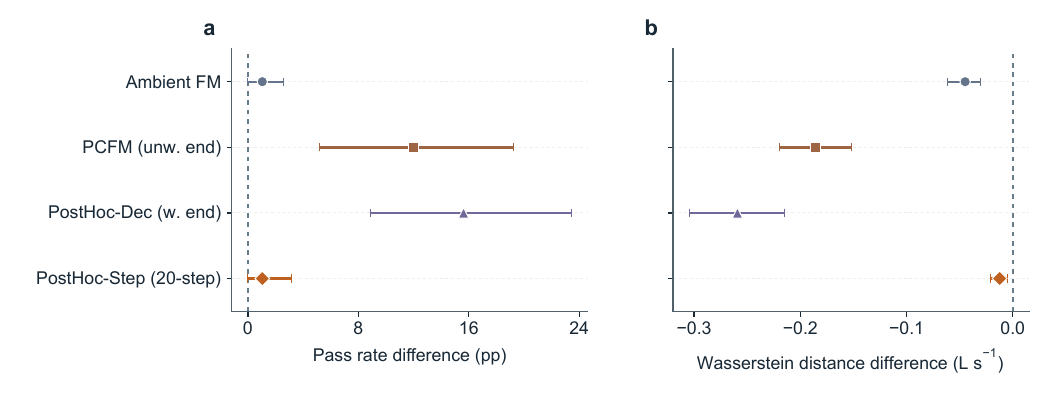}
  \caption{\textbf{Public \code{C-Town} parallel-pump multimodal benchmark (3 seeds, exact EPANET likelihood reference).}
  \textbf{Top:}~Nominal \code{PU1/PU3} (left) and \code{PU6/PU7} (right) pump-flow shift densities across 5 methods and 3 seeds. Weighted terminal projection (\code{PostHoc-Dec}) spawns a spurious central hump on \code{PU1/PU3} ($0/3$, $40.1\%$ middle-valley mass vs.\ $0.42\%$ reference), while \code{PostHoc-Step} and intrinsic \DeConFlow\ preserve both modes ($3/3$, \DeConFlow\ valley mass $1.04\%$).
  \textbf{Bottom:}~Paired 95\% CIs (\DeConFlow\ minus baseline across 32 demand/speed operating points $\times 2$ pump pairs): \DeConFlow\ raises bimodal pass rate by $+15.6$~pp vs.\ \code{PostHoc-Dec} and $+12.0$~pp vs.\ \code{PCFM}, and significantly lowers posterior $W_1$ against every baseline---including $-7.3\%$ ($-0.0124$~L/s, 3/3 seeds) vs.\ 20-step \code{PostHoc-Step}.}
  \Description{Two-part public C-Town figure showing five-row parallel-pump bimodal density comparison across PU1/PU3 and PU6/PU7 on top, and paired 95 percent confidence intervals for pass-rate difference and Wasserstein distance difference on bottom.}
  \label{fig:e10_ctown}
\end{figure*}

\begin{figure*}[t]
  \centering
  \includegraphics[width=0.70\textwidth]{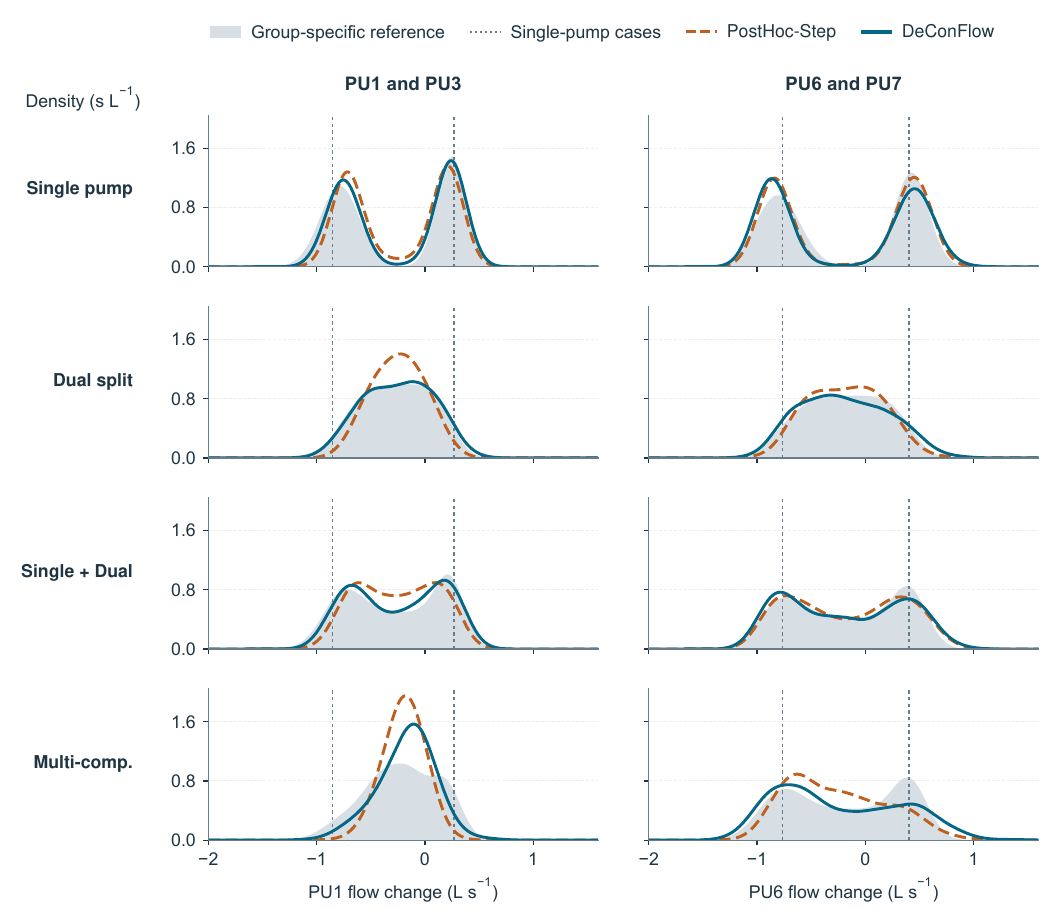}
  \caption{\textbf{Posterior density shapes under identical pressure observations across the four public \code{C-Town} fault-complexity regimes (3-seed mean KDE vs.\ exact group-specific EPANET reference).} Repeated step projection (\code{PostHoc-Step}, orange dashed) over-concentrates mass in the center and pinches posterior width on continuous dual-pump splits and multi-component (+valve/pipe) regimes, whereas intrinsic \DeConFlow\ (teal solid) tracks the physical posterior shape across all four regimes.}
  \Description{Four-by-two density panel comparing PostHoc-Step and DeConFlow against exact EPANET references on PU1/PU3 and PU6/PU7 across single pump, dual split, single plus dual mixture, and multi-component fault regimes.}
  \label{fig:ctown_densities}
\end{figure*}

\begin{figure*}[t]
  \centering
  \includegraphics[width=0.82\textwidth]{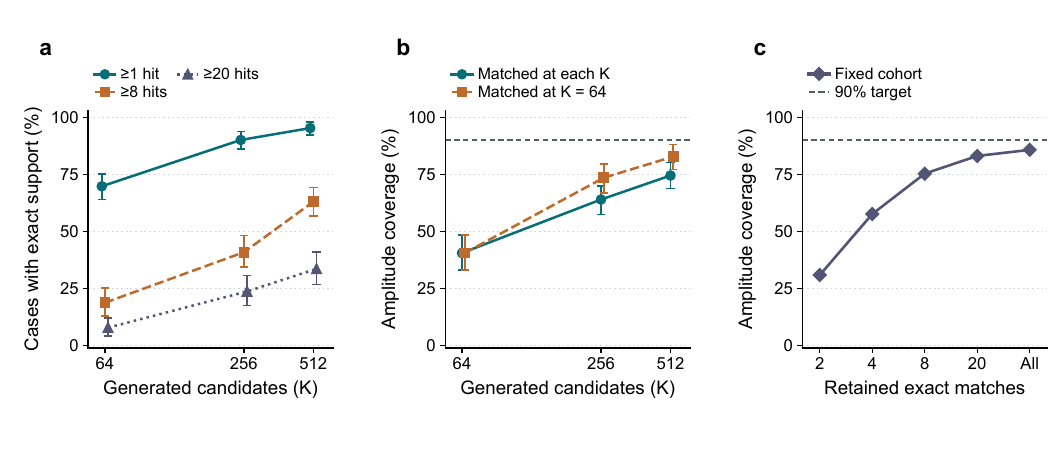}
  \caption{\textbf{Finite-$K$ sampling sensitivity across four unseen networks (128 frozen cases, nested innovation streams, $K\in\{64, 256, 512\}$) and fixed-cohort high-hit subsampling.} Increasing $K$ lifts exact full-support recall from $69.8\%$ to $95.3\%$ and conditional amplitude 90\% coverage on the fixed $K=64$-hit cohort from $40.6\%$ to $82.8\%$ ($75 \to 602$~ms).}
  \Description{Three-panel figure showing recall and conditional amplitude coverage as a function of generated candidate count K.}
  \label{fig:sampling}
\end{figure*}

\begin{figure*}[t]
  \centering
  \includegraphics[width=0.76\textwidth]{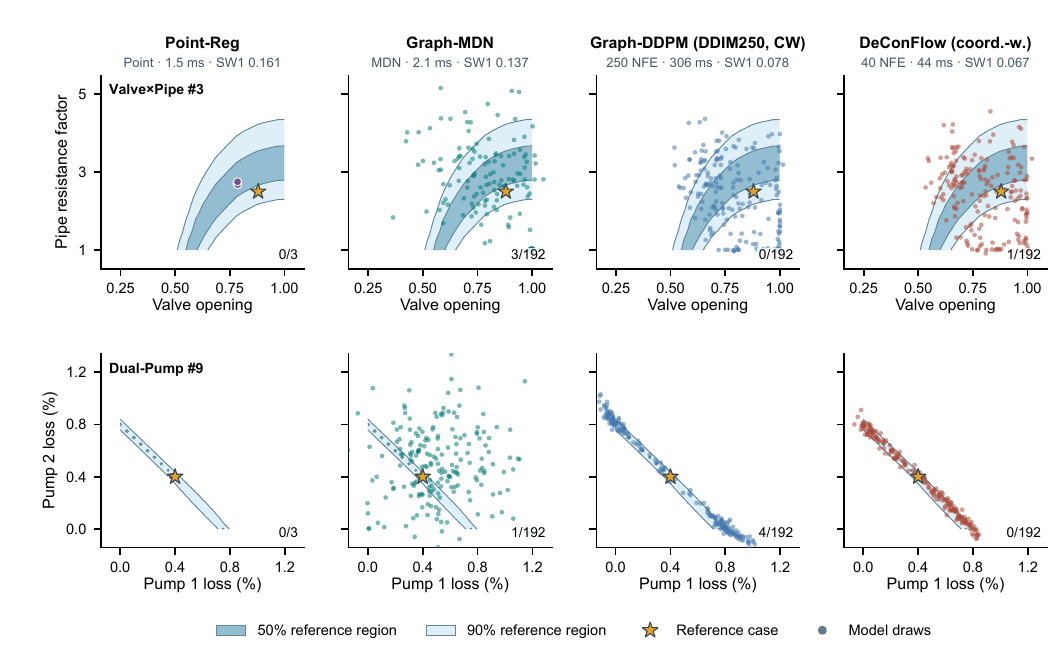}
  \caption{\textbf{Companion 2D posterior diagnostic on \code{AeroFuel-93} \code{Valve$\times$Pipe \#3} and \code{Dual-Pump \#9} (matched coordinate-weighted \code{CW} models).} Both \code{Graph-DDPM (DDIM250, CW)} and \DeConFlow\ (coord.-w.) track the curved \code{Valve$\times$Pipe} ridge, with \DeConFlow\ achieving lower SW1 ($0.067$ vs.\ $0.078$) at $7.0\times$ lower latency ($44$ vs.\ $306$~ms), while on \code{Dual-Pump \#9} \code{DDIM250} exhibits $4/192$ boundary overshoots versus $0/192$ for \DeConFlow\ (matched unbiased comparisons in Table~\ref{tab:single}a).}
  \Description{Two-by-four scatter plot grid comparing Point-Reg, Graph-MDN, Graph-DDPM DDIM250, and DeConFlow on Valve times Pipe case 3 and Dual-Pump case 9.}
  \label{fig:ridge_a2}
\end{figure*}

\begin{figure*}[t]
  \centering
  \includegraphics[width=0.72\textwidth]{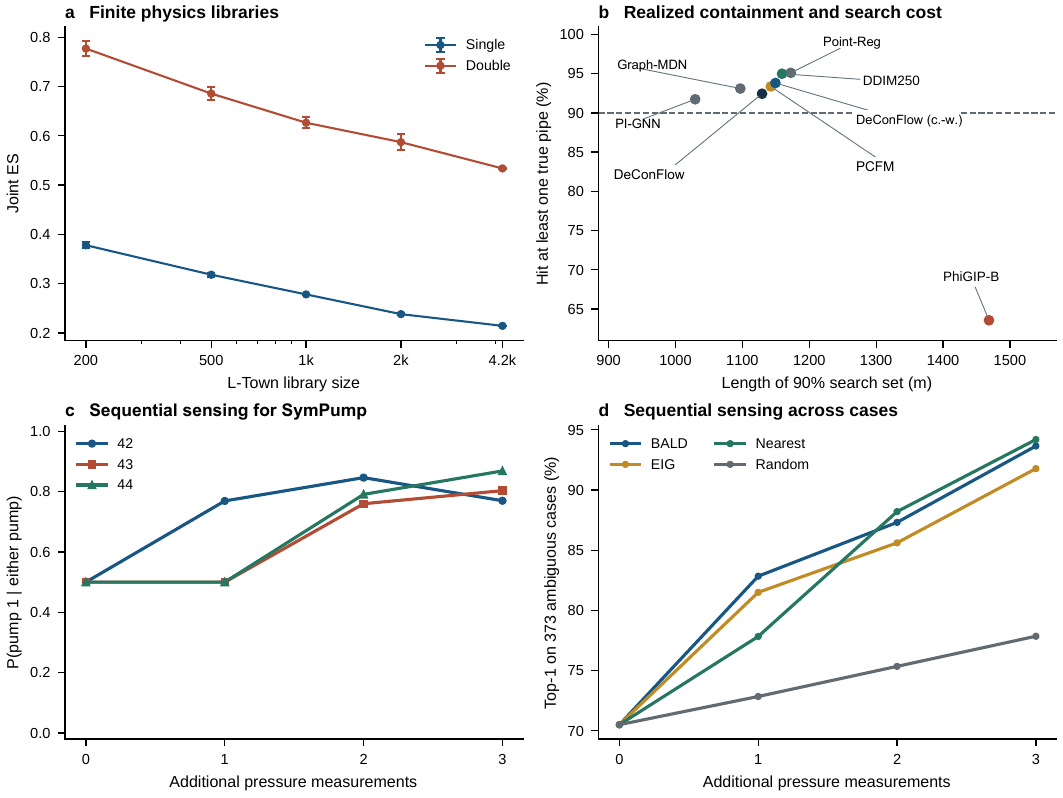}
  \caption{\textbf{Offline library collapse, operational search cost, and downstream sequential sensing.}
  \textbf{(a)}~\code{Offline-Bayes} scaling on \code{L-Town} showing dual-fault sample degeneracy ($\text{ESS}=3.12$).
  \textbf{(b)}~$90\%$ containment vs.\ search pipe length on \code{L-Town}: \DeConFlow\ saves $339$~m with $+29$~pp higher containment over \code{PhiGIP-B}.
  \textbf{(c--d)}~Downstream fault BALD on tightly coupled \code{AeroFuel-93} breaks symmetric dual-pump (\code{SymPump}) ambiguity ($P_1=0.814$ by $+3$ sensors vs.\ EIG at $0.500$) and improves Top-1 accuracy by $+5.0$~pp over nearest-branch placement at $+1$ sensor.}
  \Description{Four-panel figure showing Offline-Bayes scaling, L-Town 90 percent search pipe length scatter, SymPump disambiguation, and AeroFuel-93 active sensing accuracy.}
  \label{fig:decisions}
\end{figure*}

This appendix provides the observational non-identifiability audit (Table~\ref{tab:e1_audit}), per-network $K_\ell$ spectra and five-way causal breakdowns (Table~\ref{tab:per_net}), step-wise paired confidence intervals and $\kappa_r$ strata (Table~\ref{tab:e85_causal}), fixed-$k$ incompatibility and \code{TARP-CvM} audits (Table~\ref{tab:t2t3}), exact solver comparisons (Table~\ref{tab:solvers}), validation-only bounded screening (Table~\ref{tab:stageb}), seven-method hydraulic misspecification confidence intervals (Table~\ref{tab:e9_full}), density plots for the public \code{C-Town} parallel-pump and fault-complexity benchmarks (Figures~\ref{fig:e10_ctown}--\ref{fig:ctown_densities}), finite-$K$ sampling sensitivity (Figure~\ref{fig:sampling}), companion 2D posterior ridges (Figure~\ref{fig:ridge_a2}), and operational search and sequential sensing results (Figure~\ref{fig:decisions}).

\subsection{Reproducibility and Verification Audit}
All neural runs used NVIDIA A800-80GB GPUs with fixed seeds (\code{42--44}), FP64 null-space projections and midpoint integration, and validation-locked EMA checkpoints (cross-topology: 60 epochs; \code{L-Town}, \code{AeroFuel-93}, and isolated \code{C-Town} parallel-pump and complexity models: 200 epochs; all test and blind-lockbox splits sealed during selection, and single-net \code{C-Town} checkpoints strictly isolated from zero-shot held-out \code{C-Town}). Independent audit scripts re-read raw draws, ground truths, and 16,000 unclipped \code{EPANET 2.2} replays, verifying all paired confidence intervals within $10^{-6}$ (max misspecification audit difference $2.72\times 10^{-7}$, zero EPANET retries across all perturbed runs), independently re-simulating 165 \code{C-Town} parallel-pump models (max pressure/flow discrepancy $3.2\times 10^{-5}$~m / $1.9\times 10^{-5}$~L/s, $96\to 192$-grid oracle check 66/66 identical, 1,440 KDE/$W_1$ entries verified) and verifying all 3,840 per-input complexity $W_1$ scores within $3.1\times 10^{-14}$~L/s (with $192\times 48$ refined EPANET grid checks shifting paired gains by $<0.0005$~L/s), confirming FP64 operator identities within $6.5\times 10^{-14}$ across all 20 public grids (QR + residual refinement), and verifying permutation equivariance to $1.07\times 10^{-14}$. All 42 neural latencies in Tables~\ref{tab:cross}--\ref{tab:single} were benchmarked uniformly on one dedicated A800 ($\text{batch}=1, K=64$, 5 warmups, 264 groups / 14,208 calls, zero external GPU activity, 264/264 output checks passed; mild single-seed host jitter accounts for \code{L-Town} \code{+DecPrior}'s $119.1$~ms mean vs.\ $114.4$~ms median). All 20 public graphs, content fingerprints, splits, frozen innovation streams, and audit scripts are packaged for release.

\begin{table*}[t]
  \centering
  \caption{\textbf{Observational non-identifiability audit at $\sim 5\%$ pressure sensing.} Pairwise ideal Bayes discrimination $\le 75\%$ against a competing fault at a different component among anomalies with $\ge 95\%$ detectability versus healthy operation.}
  \label{tab:e1_audit}
  \scriptsize
  \renewcommand{\arraystretch}{0.85}
  \begin{tabular}{lcccc}
    \toprule
    Network \& Sensor Layout & Detectable Cases & Ambiguous (Cross-Location) & Ambiguous / Detectable & Separable at Full Sensing \\
    \midrule
    \code{AeroFuel-93} (non-pump, $3/58$ sensors) & 900 & 507 (405 cross-type) & \textbf{56.3\%} & 507 / 507 \\
    \code{Net3} ($5/92$ sensors) & 2,354 & 1,188 & \textbf{50.5\%} & --- \\
    \code{C-Town} ($19/388$ sensors) & 6,890 & 2,857 & \textbf{41.5\%} & --- \\
    \code{L-Town} ($39/782$ sensors) & 4,096 & 3,217 & \textbf{78.5\%} & --- \\
    \code{L-Town} (benchmark 33-sensor) & 386 & 272 & \textbf{70.5\%} & 246 / 272 \\
    \bottomrule
  \end{tabular}
\end{table*}

\begin{table*}[t]
  \centering
  \caption{\textbf{Per-network $K_\ell=(I_k+L^\top L)^{-1}$ spectrum, empirical coupled-to-decoupled variance-ratio correlation, and five-way causal-ladder Total Leak RMSE (3 seeds, 95\% CI).} Abbreviations: \code{Cpl.} = \code{Coupled-FM (FSC)}, \code{+Bal} = \code{+BalLoss}, \code{+Pri} = \code{+DecPrior}, \code{+Vel} = \code{+DecVel}, \code{Ours} = \DeConFlow. Cholesky block error is $\le 6.5\times 10^{-14}$ on all five target grids; QR + residual refinement verifies all 20 public hydraulic networks $\le 5.5\times 10^{-14}$. Extra $L^\top L$ weight reports the peak directional leak penalty inside physical pipe-flow MSE relative to explicit leak supervision.}
  \label{tab:per_net}
  \scriptsize
  \setlength{\tabcolsep}{3.2pt}
  \renewcommand{\arraystretch}{0.82}
  \begin{tabular}{lcccccc}
    \toprule
    Network ($k$ leaks) & $\lambda_{\min}$ / Mean $\bar{\kappa}$ & Extra $L^\top L$ Wt. & $\rho(\kappa_r, \text{Var}_{\text{Cpl/Dec}})$ & \code{Cpl. / +Bal / +Pri / +Vel / Ours} RMSE (L/s) & $\Delta$ (\code{+Bal}$-$\code{Ours}) [95\% CI] & $\Delta$ (\code{Cpl.}$-$\code{Ours}) [95\% CI] \\
    \midrule
    \code{Net3} ($k=9$) & 0.500 / 0.866 & $0.33\times$ & 0.950 $[0.900, 0.950]$ & 2.420 / \textbf{2.307} / 2.398 / 2.406 / 2.381 & $-0.073\ [-0.206, +0.062]$ & $+0.039\ [-0.161, +0.239]$ \\
    \code{C-Town} ($k=19$) & 0.140 / 0.583 & $2.08\times$ & 0.877 $[0.698, 0.925]$ & 1.664 / 1.413 / 1.340 / 1.146 / \textbf{1.126} & \textbf{$+0.286\ [+0.097, +0.461]$} & \textbf{$+0.537\ [+0.269, +0.795]$} \\
    \code{Balerma} ($k=21$) & 0.335 / 0.626 & $3.78\times$ & 0.813 $[0.460, 0.843]$ & 3.479 / 2.645 / 2.388 / 2.425 / \textbf{2.146} & \textbf{$+0.499\ [+0.349, +0.651]$} & \textbf{$+1.333\ [+1.122, +1.547]$} \\
    \code{KY4} ($k=24$) & 0.061 / 0.414 & $1.85\times$ & 0.931 $[0.894, 0.947]$ & 0.745 / 0.747 / 0.703 / 0.626 / \textbf{0.616} & \textbf{$+0.131\ [+0.046, +0.213]$} & \textbf{$+0.129\ [+0.047, +0.213]$} \\
    \textbf{4-Net Equal Weight} & 0.061 / 0.622 & --- & 0.841 $[0.764, 0.857]$ & 2.077 / 1.778 / 1.707 / 1.651 / \textbf{1.567} & \textbf{$+0.211\ [+0.140, +0.282]$} & \textbf{$+0.510\ [+0.410, +0.605]$} \\
    \midrule
    \code{L-Town} Orig ($k=48$) & 0.0088 / 0.252 & $42.44\times$ & 0.946 $[0.935, 0.949]$ & 0.706 / \textbf{0.701} / 0.707 / 0.903 / 0.947 & $-0.247\ [-0.305, -0.187]$ & $-0.241\ [-0.297, -0.191]$ \\
    \code{L-Town} Blind ($k=48$) & 0.0088 / 0.252 & $42.44\times$ & 0.951 $[0.922, 0.956]$ & 0.741 / 0.741 / \textbf{0.724} / 0.889 / 0.936 & $-0.195\ [-0.312, -0.103]$ & $-0.195\ [-0.314, -0.101]$ \\
    \bottomrule
  \end{tabular}
\end{table*}

\begin{table*}[t]
  \centering
  \caption{\textbf{Four-stage causal disentanglement (\code{Coupled-FM} $\to$ \code{+BalLoss} $\to$ \code{+DecPrior} $\to$ \code{+DecVel} $\to$ \DeConFlow): (a)~step-wise paired contrasts (left $-$ right, 4,000-resample 95\% CIs) and (b)~within-network median $\kappa_r$ compression-strength stratification (3 seeds).} Positive $\Delta$ on error/TARP and negative $\Delta$ on \code{Cov5} favor the right method.}
  \label{tab:e85_causal}
  \scriptsize
  \setlength{\tabcolsep}{3.4pt}
  \renewcommand{\arraystretch}{0.82}
  \textbf{(a) Four-Stage Paired Step Contrasts (\code{Cpl.}$-$\code{+Bal} = Balanced MSE; \code{+Bal}$-$\code{+Pri} = Decoupled Prior; \code{+Pri}$-$\code{+Vel} = Decoupled Velocity; \code{+Vel}$-$\code{Ours} = Orthogonal $(w,\ell)$ Loss)}\\[1.5pt]
  \begin{tabular}{llcccc}
    \toprule
    Benchmark & Metric & \code{Cpl.} $-$ \code{+Bal} & \code{+Bal} $-$ \code{+Pri} & \code{+Pri} $-$ \code{+Vel} & \code{+Vel} $-$ \code{Ours} \\
    \midrule
    4-Net Equal & Total Leak RMSE (L/s) $\downarrow$ & \textbf{$+0.299\ [0.253, 0.344]$} & \textbf{$+0.071\ [0.028, 0.114]$} & $+0.057\ [-0.005, 0.115]$ & \textbf{$+0.083\ [0.039, 0.128]$} \\
    4-Net Equal & Joint TARP $\downarrow$ & \textbf{$+0.012\ [0.006, 0.016]$} & \textbf{$+0.010\ [0.005, 0.015]$} & $-0.011\ [-0.017, -0.005]$ & \textbf{$+0.013\ [0.009, 0.017]$} \\
    4-Net Equal & Leak TARP $\downarrow$ & \textbf{$+0.004\ [0.001, 0.007]$} & $+0.003\ [-0.001, 0.008]$ & $-0.004\ [-0.007, -0.001]$ & \textbf{$+0.010\ [0.006, 0.012]$} \\
    \midrule
    \code{L-Town} Blind & Total Leak RMSE (L/s) $\downarrow$ & $-0.000\ [-0.017, 0.015]$ & $+0.018\ [-0.011, 0.044]$ & $-0.166\ [-0.236, -0.096]$ & $-0.047\ [-0.141, +0.028]$ \\
    \code{L-Town} Blind & Joint TARP $\downarrow$ & $-0.009\ [-0.015, -0.003]$ & $+0.016\ [-0.001, 0.034]$ & $+0.009\ [-0.005, 0.021]$ & \textbf{$+0.025\ [0.012, 0.038]$} \\
    \code{L-Town} Blind & 5-Way Cov90 (pp) $\uparrow$ & $+0.6\ [-5.2, +6.4]$ & $-5.1\ [-12.0, +1.6]$ & \textbf{$-12.2\ [-18.5, -6.3]$} & \textbf{$-9.1\ [-15.2, -2.5]$} \\
    \code{L-Town} Blind & Active-Site RMSE (L/s) $\downarrow$ & $-0.020\ [-0.036, -0.005]$ & $+0.005\ [-0.008, 0.019]$ & $-0.005\ [-0.022, 0.013]$ & \textbf{$+0.029\ [0.010, 0.048]$} \\
    \code{L-Town} Replay & Unclipped EPANET (pp) $\uparrow$ & $+1.1\ [-1.3, +3.6]$ & $-1.0\ [-2.9, +1.0]$ & $+8.3\ [+5.5, +11.2]$ & $-2.7\ [-5.8, +0.6]$ \\
    \bottomrule
  \end{tabular}

  \vspace{3pt}
  \textbf{(b) Compression-Strength Stratification (Strong: $\kappa_r < \text{median}$; Weak: $\kappa_r \ge \text{median}$)}\\[1.5pt]
  \begin{tabular}{llccc}
    \toprule
    Benchmark & $\kappa_r$ Stratum & Active \code{sp/R} (\code{+Bal / +Pri / +Vel / Ours}) & Active RMSE (L/s, \code{+Bal / +Pri / +Vel / Ours}) & 5-Way Cov90 (\code{+Bal / +Pri / +Vel / Ours}) \\
    \midrule
    4-Net Equal & Strong ($\kappa_r < \text{med}$) & 0.750 / 0.782 / \textbf{0.996} / \textbf{0.992} & 1.612 / 1.598 / 1.465 / \textbf{1.438} (\code{+Pri}$-$\code{+Vel} \textbf{$+0.133$}) & 40.7\% / 42.8\% / 42.4\% / \textbf{45.7\%} \\
    4-Net Equal & Weak ($\kappa_r \ge \text{med}$) & \textbf{1.020} / 0.908 / 0.789 / 0.750 & \textbf{1.800} / 1.840 / 1.876 / 1.886 (\code{+Pri}$-$\code{+Vel} $-0.036$) & \textbf{48.3\%} / 41.7\% / 44.6\% / 44.0\% \\
    \code{L-Town} Blind & Strong ($\kappa_r < \text{med}$) & 0.332 / 0.350 / 0.383 / \textbf{0.417} & 2.118 / 2.112 / 2.114 / \textbf{2.096} & 29.7\% / 45.4\% / 53.0\% / \textbf{62.8\%} \\
    \code{L-Town} Blind & Weak ($\kappa_r \ge \text{med}$) & 0.286 / 0.282 / 0.325 / \textbf{0.366} & 2.184 / 2.179 / 2.186 / \textbf{2.150} & 39.7\% / 35.4\% / 51.9\% / \textbf{60.4\%} \\
    \bottomrule
  \end{tabular}
\end{table*}

\begin{table*}[t]
  \centering
  \caption{\textbf{Proposition~\ref{prop:bias} audits: (a)~fixed-$k$ sparse support incompatibility stratification (coordinate-weighted \code{CW} vs.\ unbiased \code{Unb.}) and (b)~pre-ranking cross-block cancellation versus \code{Joint TARP-CvM} (4-net equal weight, FP64 ranks).}}
  \label{tab:t2t3}
  \scriptsize
  \setlength{\tabcolsep}{3.8pt}
  \renewcommand{\arraystretch}{0.82}
  \textbf{(a) Fixed-$k$ Stratification (Coordinate-Weighted \code{CW} vs.\ Unbiased \code{Unb.})}\\[1.5pt]
  \begin{tabular}{lccccccc}
    \toprule
    Dataset & $k$ (Cases) & Mean $\Delta_W$ & $\rho(\Delta_W, \text{CW ratio})$ & $\rho(\Delta_W, \text{Unb.\ ratio})$ & Sum Ratio (\code{CW} / \code{Unb.}) & Full Recall (\code{CW} / \code{Unb.}) & Recall $\Delta$ (\code{CW}$-$\code{Unb.}) \\
    \midrule
    4-Net Pooled & 1 (720) & 29.30 & \textbf{0.704} $[0.671, 0.734]$ & 0.129 $[0.059, 0.197]$ & 23.25$\times$ / 1.28$\times$ & 17.5\% / \textbf{80.5\%} & $-63.0$~pp $[-65.8, -60.3]$ \\
    4-Net Pooled & 2 (240) & 11.81 & \textbf{0.534} $[0.459, 0.609]$ & 0.185 $[0.073, 0.296]$ & 6.81$\times$ / 0.66$\times$ & \textbf{62.6\%} / 43.3\% & $+19.3$~pp $[+13.9, +24.6]$ \\
    \code{L-Town} Orig & 1 (750) & 48.37 & \textbf{0.881} $[0.864, 0.895]$ & 0.148 $[0.070, 0.228]$ & 20.29$\times$ / 1.03$\times$ & 26.3\% / \textbf{71.4\%} & $-45.1$~pp $[-48.5, -41.7]$ \\
    \code{L-Town} Orig & 2 (150) & 26.46 & \textbf{0.525} $[0.386, 0.647]$ & 0.134 $[-0.033, 0.305]$ & 2.55$\times$ / 0.92$\times$ & \textbf{20.7\%} / 16.0\% & $+4.7$~pp $[+1.3, +8.0]$ \\
    \code{L-Town} Blind & 1 (250) & 48.74 & \textbf{0.880} $[0.851, 0.902]$ & 0.048 $[-0.094, 0.191]$ & 20.20$\times$ / 1.04$\times$ & 25.2\% / \textbf{70.3\%} & $-45.1$~pp $[-51.1, -39.1]$ \\
    \code{L-Town} Blind & 2 (50) & 25.98 & \textbf{0.501} $[0.225, 0.711]$ & $-0.085$ $[-0.379, 0.218]$ & 2.55$\times$ / 0.88$\times$ & 24.7\% / 20.7\% & $+4.0$~pp $[-1.3, +9.3]$ \\
    \bottomrule
  \end{tabular}

  \vspace{3pt}
  \textbf{(b) Pre-Ranking Cross-Block Cancellation vs.\ \code{Joint TARP-CvM} (4-Net Equal Weight)}\\[1.5pt]
  \begin{tabular}{lcccccccc}
    \toprule
    Method & Sev.\ Ratio & Pipe sp/R & Opp.-Sign & Rank Flip & Joint TARP & Joint CvM & Per-Anchor CvM & Param / Pipe / Leak CvM \\
    \midrule
    \code{PCFM (coord.-w.)} & 15.58$\times$ & 3.73 & 85.0\% & 36.7\% & 0.249 & 0.0808 & 0.0808 & 0.3204 / 0.2306 / 0.1900 \\
    \code{DeConFlow (coord.-w.)} & 15.41$\times$ & 0.74 & 71.8\% & 1.7\% & 0.438 & 0.2419 & 0.2419 & 0.3210 / 0.1072 / 0.0872 \\
    \code{PCFM} (unbiased) & 0.92$\times$ & 4.73 & 46.9\% & 30.1\% & 0.317 & 0.1414 & 0.1416 & 0.0092 / 0.1866 / 0.1260 \\
    \code{PostHoc-Dec} & 0.92$\times$ & 0.50 & 52.2\% & 8.9\% & 0.070 & 0.0073 & 0.0076 & 0.0092 / 0.0059 / 0.0051 \\
    \textbf{\DeConFlow\ (Ours)} & \textbf{0.99$\times$} & \textbf{0.84} & 52.2\% & 10.8\% & 0.076 & 0.0091 & 0.0094 & \textbf{0.0082} / 0.0139 / \textbf{0.0044} \\
    \bottomrule
  \end{tabular}
\end{table*}

\begin{table*}[t]
  \centering
  \caption{\textbf{Exact non-neural solver comparisons: offline Bayesian library degeneracy (\code{Offline-Bayes}) and amortized-to-physical compute Pareto (\code{Online-GN}).}}
  \label{tab:solvers}
  \scriptsize
  \setlength{\tabcolsep}{3.2pt}
  \renewcommand{\arraystretch}{0.82}
  \textbf{(a) \code{Offline-Bayes} Simulation Library Scaling on \code{L-Town}} (Single vs.\ Dual Faults, 3 Repeats)\\[1.5pt]
  \begin{tabular}{llcccc}
    \toprule
    Fault Subset & Method / Library Size $N_{\text{lib}}$ & Median ESS (P10) & Joint ES $\downarrow$ & Joint TARP $\downarrow$ & Top-1 $\uparrow$ \\
    \midrule
    Concurrent Dual (150) & \code{Offline-Bayes} ($N_{\text{lib}} = 200$ / $1{,}000$) & 1.04 (1.00) / 1.87 (1.00) & $0.777 \pm 0.015$ / $0.627 \pm 0.012$ & $0.238 \pm 0.014$ / $0.176 \pm 0.012$ & 9.3\% / 15.1\% \\
    Concurrent Dual (150) & \code{Offline-Bayes} ($N_{\text{lib}} = 4{,}200$, full) & 3.12 (1.01) & $0.534 \pm 0.001$ & $0.126 \pm 0.003$ & 24.0\% \\
    Concurrent Dual (150) & \textbf{\DeConFlow\ (coord.-w.)} & --- & \textbf{0.436 $\pm$ 0.002} & \textbf{0.084 $\pm$ 0.013} & \textbf{27.3\%} \\
    All \code{L-Town} (900) & \code{Offline-Bayes} ($4{,}200$) vs.\ \textbf{\DeConFlow} & 13.59 (2.12) vs.\ --- & 0.268 vs.\ \textbf{0.263} & \textbf{0.048} vs.\ 0.060 & 19.6\% vs.\ \textbf{21.0\%} \\
    \bottomrule
  \end{tabular}

  \vspace{3pt}
  \textbf{(b) Cross-Topology Budget Pareto Frontier on 32 Matched Cases per Unseen Network} (\code{Ours} = \DeConFlow; \code{W-GN} = \code{Warm-GN}; \code{O-GN} = \code{Online-GN})\\[1.5pt]
  \begin{tabular}{lccccccc}
    \toprule
    Unseen Net & Calls (\code{Ours/W-GN/O-GN}) & Lat.~ms (\code{Ours/W-GN/O-GN}) & ES $\downarrow$ & TARP $\downarrow$ & Top-1 (\%) $\uparrow$ & Cont.@90 (\%) $\uparrow$ & Len@90 (m) \\
    \midrule
    \code{Net3} ($n=92$) & \textbf{0} / 42 / 122.5 & \textbf{49} / 491 / 2859 & 0.124 / \textbf{0.086} / 0.091 & \textbf{0.058} / 0.071 / 0.095 & \textbf{39.6} / 35.4 / 31.2 & \textbf{100} / 65.6 / 62.5 & 2771 / \textbf{899} / 1209 \\
    \code{C-Town} ($n=388$) & \textbf{0} / 42 / 139.0 & \textbf{63} / 1346 / 3788 & 0.104 / 0.042 / \textbf{0.035} & 0.055 / 0.057 / \textbf{0.022} & \textbf{59.4} / 56.2 / \textbf{59.4} & \textbf{96.9} / 64.6 / 78.1 & 1354 / \textbf{264} / 296 \\
    \code{Balerma} ($n=443$) & \textbf{0} / 42 / 151.5 & \textbf{63} / 825 / 2282 & 0.289 / 0.146 / \textbf{0.067} & 0.095 / 0.114 / \textbf{0.052} & 53.1 / 58.3 / \textbf{62.5} & \textbf{100} / 64.6 / 62.5 & 3283 / \textbf{520} / 771 \\
    \code{KY4} ($n=959$) & \textbf{0} / 42 / 116.0 & \textbf{135} / 2244 / 5497 & \textbf{0.050} / 0.059 / 0.051 & 0.091 / 0.074 / \textbf{0.052} & 16.7 / \textbf{17.7} / 12.5 & \textbf{94.8} / 27.1 / 21.9 & 3908 / 576 / \textbf{555} \\
    \bottomrule
  \end{tabular}
\end{table*}

\begin{table*}[t]
  \centering
  \caption{\textbf{Validation-only logit-bounded hierarchical screening (rejected by preregistered stop rule; Seed 42, test graphs and blind lockbox sealed).}}
  \label{tab:stageb}
  \footnotesize
  \renewcommand{\arraystretch}{0.85}
  \begin{tabular}{lcccc}
    \toprule
    Criterion & Gate & \code{Bounded-Flow} (Logit Flow) & \code{Bounded-Gauss} (Logit Gauss) & Flow $-$ Gauss [95\% CI] \\
    \midrule
    \code{L-Town} Unclipped EPANET Replay & $\ge 90\%$ & \textbf{99.25\%} & \textbf{99.25\%} & $0.000\ [-0.005, 0.005]$ \\
    \code{L-Town} Val ES / TARP & $\le 0.270$ / $\le 0.08$ & 0.278 / \textbf{0.049} & 0.370 / 0.075 & \textbf{$-0.092$} / \textbf{$-0.026$} \\
    \code{AeroFuel-93} Valve$\times$Pipe / Dual-Pump SW1 & $\le 0.08$ / $\le 0.05$ / Pass & 0.157 / \textbf{0.044} / Fail & 0.161 / 0.081 / Fail & $-0.005$ / \textbf{$-0.037$} \\
    3-Val Cross-Net ES / TARP & $\le 0.400$ / $\le 0.12$ & 0.428 / 0.155 & 0.460 / 0.248 & \textbf{$-0.031$} / \textbf{$-0.093$} \\
    Oracle-Support Amp.\ 90\% Cov (Width) & $\ge 80\%$ & \textbf{81.6\%} (\textbf{0.341}) & 81.2\% (0.588) & $+0.004$ (\textbf{42\% narrower}) \\
    \bottomrule
  \end{tabular}
\end{table*}

\begin{table*}[t]
  \centering
  \caption{\textbf{Complete zero-retraining hydraulic misspecification audit on \code{L-Town} (300 blind cases, 3 seeds, 4,000-resample paired 95\% CIs).} Panel~(a) compares all 7 frozen models under severe pipe roughness ($\pm 20\%$) and global demand drift ($\pm 10\%$, static ref.; zero EPANET retries; true-demand mass residuals $8.4\times 10^{-7}$~L/s on nominal/roughness, $6.0\times 10^{-3}$~L/s on nodal demand, $6.8\times 10^{-3}$~L/s on global drift for conservation-exact models vs.\ $0.145\text{--}0.345$~L/s for non-conservative \code{Ambient FM}/\code{Graph-MDN}$^\dagger$; \textbf{bold} = best conservation-exact). Panel~(b) reports difference-in-differences degradation contrasts $\Delta\Delta$ relative to nominal and matched-baseline recovery.}
  \label{tab:e9_full}
  \scriptsize
  \setlength{\tabcolsep}{2.4pt}
  \renewcommand{\arraystretch}{0.80}
  \textbf{(a) Seven-Method Comparison on Pipe Roughness ($\pm 20\%$) and Global Demand Drift ($\pm 10\%$, Static Reference)}\\[1.5pt]
  \begin{tabular}{lccccccc}
    \toprule
    Method & Rough.\ J-TARP $\downarrow$ & Rough.\ Cov90 $\uparrow$ & Rough.\ Recall $\uparrow$ & Drift J-TARP $\downarrow$ & Drift Cov90 $\uparrow$ & Drift Cov5 $\uparrow$ & Drift L-TARP $\downarrow$ \\
    \midrule
    \code{DeConFlow (Ours)} & \textbf{0.165} $[0.132,0.195]$ & 85.8\% $[82.2,88.9]$ & \textbf{52.0\%} $[47.2,56.8]$ & \textbf{0.147} $[0.113,0.184]$ & 73.0\% $[68.7,77.2]$ & 39.3\% $[29.9,50.0]$ & \textbf{0.061} $[0.036,0.098]$ \\
    \code{PostHoc-Dec} & 0.184 $[0.152,0.214]$ & \textbf{87.0\%} $[83.8,89.9]$ & 51.6\% $[46.9,56.2]$ & 0.149 $[0.115,0.187]$ & \textbf{73.1\%} $[68.6,77.2]$ & \textbf{42.0\%} $[30.6,53.8]$ & 0.070 $[0.040,0.107]$ \\
    \code{Coupled-FM (FSC)} & 0.193 $[0.164,0.226]$ & 39.0\% $[34.0,44.0]$ & 35.9\% $[31.4,40.3]$ & 0.186 $[0.161,0.215]$ & 31.8\% $[27.0,36.8]$ & 21.5\% $[14.4,29.0]$ & 0.118 $[0.096,0.146]$ \\
    \code{PCFM} & 0.230 $[0.200,0.263]$ & 35.7\% $[30.9,40.7]$ & 51.6\% $[46.9,56.2]$ & 0.217 $[0.193,0.247]$ & 26.9\% $[22.6,31.4]$ & 14.4\% $[6.6,22.5]$ & 0.182 $[0.151,0.217]$ \\
    \code{Ambient FM}$^\dagger$ & 0.209 $[0.188,0.234]$ & 87.0\% $[83.8,89.9]$ & 51.6\% $[46.9,56.2]$ & 0.198 $[0.182,0.219]$ & 73.1\% $[68.6,77.2]$ & 42.0\% $[30.6,53.8]$ & 0.070 $[0.040,0.107]$ \\
    \code{PostHoc-WCoupled} & 0.333 $[0.301,0.365]$ & 24.7\% $[20.3,29.3]$ & 51.6\% $[46.9,56.2]$ & 0.279 $[0.251,0.310]$ & 20.7\% $[16.8,24.7]$ & 8.9\% $[3.1,15.4]$ & 0.212 $[0.179,0.248]$ \\
    \code{Graph-MDN}$^\dagger$ & 0.154 $[0.137,0.174]$ & 95.2\% $[93.0,97.2]$ & 4.1\% (nat.\ 8.7\%) & 0.153 $[0.138,0.174]$ & 79.4\% $[75.1,83.7]$ & --- ($n\!=\!2.7$) & 0.091 $[0.072,0.117]$ \\
    \bottomrule
  \end{tabular}

  \vspace{3pt}
  \textbf{(b) Paired Degradation Contrasts ($\Delta\Delta$; positive ES/TARP or negative Cov90/Recall favors \DeConFlow) and Matched-Baseline Recovery}\\[1.5pt]
  \begin{tabular}{llcccc}
    \toprule
    Hydraulic Regime & Contrast & $\Delta\Delta$ ES & $\Delta\Delta$ J-TARP & $\Delta\Delta$ Tot.\ Cov90 (pp) & $\Delta\Delta$ Recall (pp) \\
    \midrule
    Roughness $\pm 10\%$ & \code{Coupled-FM} $-$ \DeConFlow & \textbf{$+0.0062\ [+0.0043,+0.0082]$} & $-0.0110\ [-0.0345,+0.0150]$ & \textbf{$-19.9\ [-24.7,-14.8]$} & $-2.2\ [-5.7,+1.1]$ \\
    Roughness $\pm 20\%$ & \code{Coupled-FM} $-$ \DeConFlow & \textbf{$+0.0131\ [+0.0099,+0.0166]$} & $-0.0122\ [-0.0372,+0.0167]$ & \textbf{$-37.8\ [-43.6,-32.1]$} & \textbf{$-9.2\ [-14.0,-4.9]$} \\
    Nodal Demand $\pm 10\%$ & \code{Coupled-FM} $-$ \DeConFlow & \textbf{$+0.0007\ [+0.0002,+0.0012]$} & $-0.0110\ [-0.0337,+0.0120]$ & $-2.4\ [-5.4,+0.3]$ & $+0.9\ [-1.1,+2.8]$ \\
    Global Drift $\pm 10\%$ & \code{Coupled-FM} $-$ \DeConFlow & $-0.0062\ [-0.0105,-0.0016]$ & $-0.0024\ [-0.0259,+0.0235]$ & \textbf{$-32.2\ [-38.3,-26.0]$} & $-2.3\ [-6.8,+2.0]$ \\
    Roughness $\pm 10\%$ & \code{PostHoc-Dec} $-$ \DeConFlow & \textbf{$+0.0039\ [+0.0022,+0.0055]$} & \textbf{$+0.0121\ [+0.0013,+0.0222]$} & $+1.6\ [+0.2,+2.9]$ & $+0.4\ [-2.3,+3.1]$ \\
    Roughness $\pm 20\%$ & \code{PostHoc-Dec} $-$ \DeConFlow & \textbf{$+0.0063\ [+0.0033,+0.0097]$} & \textbf{$+0.0170\ [+0.0031,+0.0296]$} & $+4.4\ [+2.9,+6.2]$ & $-2.1\ [-5.3,+1.0]$ \\
    \cmidrule(lr){1-6}
    Global Drift (Match $-$ Static) & \DeConFlow & $+0.0870\ [+0.0665,+0.1102]^\S$ & $+0.0786\ [+0.0268,+0.1306]^\S$ & \textbf{$+13.6\ [+9.2,+18.0]$} & \textbf{$+15.2\ [+11.8,+18.8]$} \\
    \bottomrule
  \end{tabular}

  \vspace{2pt}
  \parbox{0.96\textwidth}{\scriptsize $^\S$Matched differencing removes global pressure drift from sensor inputs (restoring \DeConFlow\ recall to $61.4\%$, Cov5 by $+20.6$~pp $[+10.4,+30.8]$, Tot.\ RMSE by $-1.022$~L/s $[-1.710,-0.272]$, and MedAE to $0.39$~L/s), while full-state ES/TARP targets still score against the static nominal reference (increasing full-grid pressure RMSE from $0.0657$ to $0.1104$~m).}
\end{table*}

\end{document}